\documentclass[preprint,12pt,authoryear]{elsarticle}

\usepackage{amsmath, amssymb, amsthm}
\usepackage{mathtools}

\usepackage{tikz-cd}
\usepackage{tikz}
\usetikzlibrary{positioning, arrows.meta, calc, patterns}

\usepackage{listings}

\usepackage{booktabs}
\usepackage{microtype}
\usepackage{hyperref}
\usepackage{orcidlink}
\usepackage{array}
\newcolumntype{P}[1]{>{\raggedright\arraybackslash}p{#1}}

\newtheorem{definition}{Definition}[section]
\newtheorem{proposition}[definition]{Proposition}

\newtheorem{remark}[definition]{Remark}

\definecolor{codebg}{rgb}{0.96,0.96,0.96}
\definecolor{codegreen}{rgb}{0.0,0.5,0.0}
\definecolor{codegray}{rgb}{0.5,0.5,0.5}
\definecolor{codepurple}{rgb}{0.58,0,0.82}

\lstdefinestyle{python}{
    backgroundcolor=\color{codebg},
    basicstyle=\ttfamily\footnotesize,
    commentstyle=\color{codegreen},
    keywordstyle=\color{blue}\bfseries,
    stringstyle=\color{codepurple},
    numberstyle=\tiny\color{codegray},
    breaklines=true,
    frame=single,
    language=Python,
    numbers=left,
    numbersep=5pt,
    showstringspaces=false,
    tabsize=4,
}

\begin{document}
\setlength{\emergencystretch}{2em}
\hypersetup{pageanchor=false}

\begin{frontmatter}

\title{Toposes as Bridges for Verifying Semantic Interoperability Across Lifecycle Bill-of-Materials Views}

\author[meedia]{Thomas Paviot\texorpdfstring{\,\orcidlink{0000-0002-3380-8845}}{}\corref{cor1}}
\ead{tpaviot@meedia.ai}
\cortext[cor1]{Corresponding author}

\author[meedia]{Virginie Fortineau\texorpdfstring{\,\orcidlink{0000-0001-7043-4849}}{}}
\ead{vfortineau@meedia.ai}

\author[lamih,ensam]{Samir Lamouri\texorpdfstring{\,\orcidlink{0000-0003-3868-9280}}{}}
\ead{samir.lamouri@ensam.eu}

\affiliation[meedia]{organization={meeDIA},
            addressline={15 rue Glais Bizoin},
            postcode={35000},
            city={Rennes},
            country={France}}

\affiliation[lamih]{organization={LAMIH CNRS/Universit\'{e} Polytechnique Hauts-de-France},
            addressline={Campus Mont Houy},
            postcode={59313},
            city={Valenciennes Cedex 9},
            country={France}}

\affiliation[ensam]{organization={Arts et M\'{e}tiers Institute of Technology},
            addressline={151 boulevard de l'H\^{o}pital},
            postcode={75013},
            city={Paris},
            country={France}}

\begin{abstract}
This paper introduces a symbolic AI workflow that combines knowledge representation (geometric theories, bridge morphisms) with automated reasoning (SMT solving) to provide machine-checkable verification and obstruction diagnosis for semantic correspondences between heterogeneous data models.

The workflow targets semantic interoperability across engineering, manufacturing, and service Bill-of-Materials views in product lifecycle management, where data exchanged between design, manufacturing, and maintenance platforms may be structurally correct yet semantically wrong. Existing schema-matching, ontology-alignment, and model-transformation approaches help construct correspondences, but they rarely provide formal evidence that a transferred fragment is semantically valid or pinpoint why a mapping fails. The proposed method encodes schemas as geometric theories, correspondences as bridge morphisms, and uses SMT solving to decide whether a lifecycle-data fragment preserves meaning under stated applicability conditions or, when it does not, to localize the obstruction.

Three layers are evaluated: a pedagogical Part--Material example establishing the formal mechanism; a curated aerospace-style case study covering eBOM/mBOM/sBOM fragments with 16 entity sorts, 77 function symbols, and 33 theory-internal axioms; and a public NIST benchmark used as a reproducible bridge-coverage study on open lifecycle artifacts. The solver-backed campaign comprises 31 verification checks. On the curated industrial case, median runtimes range from 2.8\,ms for obstruction checks to 204.9\,ms for full consistency, with all checks below 1\,s. On the public fragment, the method supports exact manufacturing-to-inspection correspondence for 56 of 60 runs (93.3\%) and localizes four unmatched runs to identifier-level obstructions. These results show that symbolic AI can deliver verifiable semantic-assurance evidence on bounded lifecycle-integration corridors.
\end{abstract}


\end{frontmatter}
\hypersetup{pageanchor=true}

%==============================================================================
\section{Introduction}
\label{sec:intro}
%==============================================================================

Semantic interoperability across product lifecycle systems remains difficult. In industrial environments, design, manufacturing, and maintenance platforms exchange product data routinely, yet syntactic correctness does not guarantee semantic preservation. The cost is familiar: delayed engineering changes, duplicated validation, inconsistent downstream analyses, and repeated integration rework.

The problem is especially sharp across engineering, manufacturing, and service Bill-of-Materials views. These views describe related product structures, but from different operational standpoints: design intent, manufacturing execution, and serviceability. Their correspondence is therefore often conditional rather than global. A mapping may be valid only on a restricted fragment, and when it fails, current toolchains rarely identify the exact semantic reason~\cite{Panetto2016,Weichhart2021,AbdelAtyNegri2024,Holterman2024}.

From an AI perspective, this is a knowledge-representation and automated-reasoning problem. The semantics of a mapping must be explicit enough to support verification, and the reasoning layer must decide whether the mapping preserves meaning under stated constraints. Existing approaches address different stages of this pipeline: machine-learning-based schema matchers and embedding-based ontology aligners produce ranked candidate correspondences~\cite{Rahm2001,ElHaddadi2024}, knowledge graphs and ontologies provide richer semantic context~\cite{Pereira2021,Adamczyk2020,Gupta2021}, and large language models have recently shown promise for zero-shot schema matching~\cite{Narayan2022}. However, these approaches share a common limitation: they do not provide machine-checkable evidence that a transferred fragment is semantically valid, nor do they localize the obstruction when it is not. Statistical and neural methods are well suited to \emph{suggesting} correspondences; what is missing is a complementary layer that \emph{verifies} them.

This paper proposes a symbolic AI workflow for semantic interoperability verification in product lifecycle engineering. Symbolic AI---knowledge representation coupled with automated reasoning---has a long history as a core AI paradigm~\cite{Russell2020}, and remains the method of choice when the task demands formal guarantees, explainability, and compositional reasoning rather than statistical prediction. The AI contribution lies in the formalization pipeline (geometric theories as a knowledge-representation formalism for schemas, bridge morphisms for correspondences) and the solver-backed verification layer that provides machine-checkable verdicts and obstruction diagnosis. Schemas are encoded as geometric theories, correspondences as bridge morphisms, and satisfiability modulo theories (SMT) solving is used to verify whether a lifecycle-data fragment preserves meaning or, when it does not, to diagnose the obstruction. The approach is designed to complement, not replace, neural and statistical methods: it occupies the verification stage of a pipeline whose upstream stages may use ML-based matching or LLM-assisted alignment. This positioning is consistent with the growing recognition that neuro-symbolic architectures---combining the pattern-recognition strengths of neural methods with the guarantees of symbolic reasoning---offer a more robust AI pipeline than either paradigm alone~\cite{Garcez2023,Marcus2020}. The paper targets a gap left open by recent digital-thread and smart-manufacturing literature: many contributions clarify integration objectives or propose semantic architectures, but fewer provide a machine-checkable criterion for when a lifecycle correspondence is safe to trust~\cite{Adamczyk2020,Pereira2021,AbdelAtyNegri2024}.

The evaluation is deliberately stratified: a pedagogical Part--Material case establishes the formal mechanism; a curated aerospace-style case study verifies bridgeable fragments under make-or-buy and repairability conditions; and a public NIST lifecycle benchmark provides a reproducible bridge-coverage study and obstruction diagnosis on open artifacts.

The paper makes three contributions. First, it introduces a symbolic-AI verification workflow that turns heterogeneous lifecycle schemas and candidate correspondences into machine-checkable geometric-logic specifications. Second, it shows on a curated eBOM/mBOM/sBOM case that the workflow can validate bridgeable fragments, identify applicability conditions such as make-or-buy and repairability, and localize the exact obstruction when those conditions fail. Third, it provides a reproducible coverage assessment on a public NIST benchmark, where the method supports exact manufacturing-to-inspection correspondence for 56 of 60 audited runs and classifies the four unmatched runs into distinct obstruction categories. Table~\ref{tab:aei-positioning} maps the method to engineering tasks and expected value.

The intended contribution is a \emph{design-time verification method validated on industrial and public lifecycle data}: not a deployment-ready integration stack, but a semantic-assurance layer for bounded lifecycle corridors. The method addresses an engineering need---machine-checkable evidence that a candidate mapping preserves meaning on a stated fragment---that existing schema-matching, ontology-alignment, and transformation tools do not currently provide. This positioning is consistent with recent work on AI for engineering design, smart manufacturing, and knowledge-guided industrial models~\cite{Yuksel2023EAAI,Cerqueus2025EAAI,Wang2025EAAI}, and argues for symbolic AI as a complementary engineering-AI paradigm alongside prediction and optimization. The verification guarantees provided by the method---formal soundness, compositional bridge reasoning, and localized diagnosis---are intrinsically symbolic properties that cannot be obtained from statistical or neural approaches alone.

From a mathematical standpoint, the paper provides the first engineering application of Caramello's \emph{Toposes as Bridges} program~\cite{Caramello2010,Caramello2017}. While the topos-theoretic framework has produced significant results in pure mathematics---connecting model theory, algebraic geometry, and proof theory---it has not previously been instantiated on industrial data models or validated with automated solvers on lifecycle integration scenarios. The present work demonstrates that this theoretical toolbox can be made operational for engineering verification, opening a new application corridor for topos theory.

\subsection{Research Questions and Evaluation Logic}
\label{subsec:research-questions}

To align the contribution with engineering-validation expectations, the paper is organized around three research questions.

\textbf{RQ1.} How can semantic correspondences between heterogeneous lifecycle views be formalized in a way that is explicit, reusable, and machine-checkable?

\textbf{RQ2.} To what extent can such a formalization serve as a basis for automated qualification of a mapping before deployment?

\textbf{RQ3.} To what extent does the approach provide an engineering-usable diagnosis when full interoperability cannot be justified?

The evaluation is matched to those questions. The pedagogical case primarily validates RQ1 and establishes the strongest logical form used in the paper: explicit formalization, explicit equivalence argument, and solver-backed verification on a small model. The curated industrial case primarily validates RQ2 and RQ3 by testing whether the method can qualify lifecycle mappings on an engineering-meaningful fragment, recover bridged attributes on the supported corridor, and diagnose applicability failures when the bridge cannot be extended. The public NIST benchmark then provides an external validation layer for RQ3, asking whether the same modeling discipline remains informative as a bridge-coverage and obstruction-audit method on public, standard-derived artifacts. This staged design therefore separates three claim levels: formal mechanism, engineering qualification on a bounded industrial fragment, and externally reproducible diagnostic value on public artifacts.

\begin{table}[t]
\centering
\caption{AI-driven verification mapped to engineering tasks: knowledge represented, automated-reasoning guarantees, and expected engineering value.}
\label{tab:aei-positioning}
\scriptsize
\resizebox{\textwidth}{!}{%
\begin{tabular}{P{2.6cm}P{3.2cm}P{4.1cm}P{4.1cm}}
\toprule
\textbf{Engineering task} & \textbf{Knowledge represented} & \textbf{Reasoning / guarantee} & \textbf{Expected engineering value} \\
\midrule
BOM synchronization & Entity correspondences, identifiers, material constraints & Round-trip checks and obstruction diagnosis on the verified bridgeable fragment & Earlier detection of unsafe mappings before deployment \\
Lifecycle traceability & Composed bridges across design, manufacturing, and service views & Verification of which lifecycle attributes remain coherent across views & Formally traceable Digital Thread fragments \\
Change-impact analysis & Explicit assumptions delimiting bridge applicability & Identification of conditions under which equivalence fails & Better scoping of engineering change propagation \\
Integration governance & Formalized bridge axioms and solver verdicts & Machine-checkable evidence for release / no-release decisions & Traceable semantic assurance upstream of ETL and API mappings \\
\bottomrule
\end{tabular}
}
\end{table}

The remainder of the paper is organized as follows. Section~\ref{sec:related} reviews related work and positions the research gap. Section~\ref{sec:workflow} introduces the engineering problem and the verification workflow. Section~\ref{sec:foundations} summarizes the formal foundations of the bridge construction. Sections~\ref{sec:case-pedagogical}--\ref{sec:nist} present the pedagogical case study, the industrial Bill-of-Materials case study, and the public NIST benchmark validation. Sections~\ref{sec:results} and~\ref{sec:deployment} discuss the cross-case results and the deployment implications. Section~\ref{sec:validity} outlines threats to validity, and Section~\ref{sec:conclusion} concludes the paper.

%==============================================================================
\section{Related Work and Research Gap}
\label{sec:related}
%==============================================================================

\subsection{Semantic Interoperability in Engineering Information Systems}
\label{subsec:interop}

Interoperability can be decomposed into technical, syntactic, semantic, and organizational layers~\cite{Panetto2016,Weichhart2021}. The semantic layer is the most demanding because it requires showing that structurally different representations preserve meaning~\cite{FortineauPaviotLamouri2013,Pereira2021,Acharya2024}.

\paragraph{Standardized reference models}
In industrial engineering, the problem is especially acute in multi-CAD and PLM environments. Product data must circulate between design tools, simulation environments, manufacturing execution systems, and enterprise PLM platforms. Each system maintains its own internal data model, and translation between them remains a major source of data loss and inconsistency~\cite{Sudarsan2005,Panetto2016,AbdelAtyNegri2024,Holterman2024}. Standardized reference models such as STEP, PLCS, ISO~15926, and IFC have long sought to mitigate this heterogeneity, but they do not eliminate the semantic gap between independently developed lifecycle views.
While these standards have achieved significant adoption, semantic gaps persist even when syntactic conformance is achieved~\cite{Pratt2001,Holterman2024}. Rachuri et al.~\cite{Rachuri2008} identified the need for formal methods to complement existing specification approaches, and recent digital-thread roadmaps still emphasize the same need for semantically robust lifecycle integration~\cite{Holterman2024}.

\paragraph{Ontology-based approaches}
Ontology-based research pursues the same objective by formalizing product-data semantics. Approaches such as ONTO-PDM~\cite{Panetto2012} and OntoSTEP~\cite{Barbau2012} connect standardized schemas to semantic-web technologies and enable richer querying and reasoning. Reviews and recent case studies confirm both the relevance of semantic-web techniques for Industry~4.0 and the difficulty of aligning independently developed ontologies across manufacturing networks~\cite{FortineauPaviotLamouri2013,Adamczyk2020,Pereira2021,Hafidi2023,Magas2024}. Gupta and Gurumoorthy~\cite{Gupta2021} illustrate the promise of ontology-based PLM mapping, but also its cost. The main limitation for the present paper is straightforward: ontology and architecture layers enrich semantics, but they do not by themselves tell an engineering team whether a specific lifecycle fragment is safe to release across systems or which axiom blocks that release.

The same issue appears in digital-thread research. The \emph{digital thread} has sharpened the demand for principled lifecycle interoperability~\cite{Hedberg2016,Zhang2024DigitalThread,AbdelAtyNegri2024,Holterman2024}, but recent reviews still report conceptual fragmentation, uneven lifecycle granularity, and weak formal criteria for trustworthy end-to-end continuity~\cite{AbdelAtyNegri2024}. Knowledge-graph fusion and integration frameworks improve linkage across views~\cite{Kwon2020,Wu2025}, but they still leave open the question that matters here: when is a lifecycle correspondence semantically safe, and how should failure be diagnosed?

\paragraph{Knowledge-intensive engineering tasks}
This question matters because lifecycle data support downstream tasks such as BOM synchronization, engineering change propagation, process planning, inspection, maintenance planning, and traceability. In these settings, the issue is not only exchange, but whether the receiving system can rely on transferred data without reinterpreting hidden assumptions. That is why the problem must be treated as one of representation, qualification, and diagnosis rather than file conversion alone.

\paragraph{AI-based schema matching and ontology alignment}
The interoperability problem is closely related to \emph{schema matching} and \emph{ontology alignment}, two long-standing AI tasks in database and knowledge-engineering research~\cite{Rahm2001,ElHaddadi2024}. Classical approaches combine linguistic, structural, and instance-based signals. More recent work applies machine learning: embedding-based matchers use word2vec or graph neural networks to learn schema representations and predict correspondences~\cite{Zhang2022EntityAlignment}; deep learning-based ontology aligners participate in the annual Ontology Alignment Evaluation Initiative (OAEI), with recent systems achieving strong F1 scores on benchmark tracks~\cite{Faria2013}. These methods improve matching throughput and can handle schema heterogeneity at scale, but they produce \emph{ranked candidate correspondences} (probabilistic or similarity-based) rather than machine-checkable evidence that a mapping preserves specified semantic properties.

\paragraph{Large language models and foundation models}
Most recently, large language models (LLMs) have been applied to schema matching and data integration tasks. Narayan et al.~\cite{Narayan2022} demonstrated that pre-trained language models can perform zero-shot schema matching by leveraging column descriptions and value patterns. Subsequent work has explored LLM-based ontology alignment, entity resolution, and data transformation~\cite{Fernandez2023LLMDisrupt}. While these approaches achieve impressive coverage with minimal task-specific training, they inherit the limitations of all statistical methods for verification: they cannot guarantee logical consistency, cannot provide formal certificates, and their failure modes are opaque rather than diagnosable. The present paper addresses precisely this complementary need.

\paragraph{Knowledge graphs and graph-based reasoning}
Knowledge graphs have become a dominant paradigm for representing and reasoning over heterogeneous engineering data~\cite{Kwon2020,Wu2025}. In manufacturing, knowledge graphs support product configuration, supply chain integration, and defect tracing. Graph-based reasoning techniques---including graph neural networks, link prediction, and knowledge graph completion---provide AI-driven inference over structured data. However, these approaches reason over \emph{instances} (entities and relations) rather than \emph{schemas} (structural constraints and axioms). They can infer missing links in a knowledge graph, but they do not address the upstream question of whether the graph's schema-level correspondence preserves semantic properties across lifecycle views.

\paragraph{Symbolic AI and neuro-symbolic integration}
The present work belongs to the symbolic AI tradition: knowledge representation coupled with automated reasoning~\cite{Russell2020}. Within the AI landscape, symbolic methods provide guarantees that neural methods cannot: formal soundness, compositionality, and explainable diagnosis. Recent work on neuro-symbolic AI~\cite{Garcez2023,Marcus2020} argues that combining neural pattern recognition with symbolic reasoning yields more robust AI systems than either paradigm alone. In the context of interoperability, this suggests a pipeline architecture: neural or statistical methods (schema matchers, embedding-based aligners, LLM-assisted mapping) handle the \emph{discovery} stage, while symbolic methods (the present workflow) handle the \emph{verification} stage. The contribution of this paper is positioned at the verification stage of such a pipeline.

\paragraph{Model transformation approaches}
In model-driven engineering, languages such as ATL~\cite{Jouault2008ATL}, QVT~\cite{OMG_QVT}, and Epsilon~\cite{Kolovos2008Epsilon} provide mature constructs for mapping between metamodels. Their weakness is not execution but semantics: a transformation may be syntactically correct while still violating target invariants. The same holds for PLM-native mapping configurations, whose semantic choices are often implicit and therefore difficult to audit, compose, or formally qualify.

\paragraph{Limitations and the gap addressed}
Despite these advances, the main approaches share a common weakness from the present AI perspective: they help construct or suggest mappings, but they do not sharply characterize when those mappings preserve meaning. Standardized models do not \emph{prove} semantic equivalence; ontology-based approaches do not automatically guarantee consistent induced transformations; ML-based schema matching and LLM-based alignment return ranked candidates, not formal certificates; knowledge graph reasoning operates at the instance level; transformation languages remain imperative. More generally, the field lacks a unified way to (i)~\emph{represent} interoperability assumptions as formal knowledge, (ii)~\emph{reason} automatically about whether those assumptions hold, and (iii)~\emph{diagnose} which specific constraint causes failure. The present work addresses that gap through geometric theories and SMT-based reasoning, positioned as the verification complement to upstream discovery methods.

\subsection{Logic- and Category-Theoretic Foundations for Interoperability}
\label{subsec:categorical-data}

The limitations above point to a common gap: the absence of a mathematical criterion for semantic preservation. Category theory offers a natural language for such criteria, and several lines of work have used it to seek stronger foundations for data integration.

\paragraph{Functorial data migration} Spivak~\cite{Spivak2012} proposed modeling database schemas as finitely presented categories, where objects represent tables and morphisms represent foreign key relationships. In this framework, a schema mapping $F : \mathcal{C} \to \mathcal{D}$ between two schema-categories induces three adjoint data migration functors: $\Delta_F$ (pullback), $\Sigma_F$ (left pushforward), and $\Pi_F$ (right pushforward). These functors provide a principled and compositional way to move data between schemas, with correctness guaranteed by the adjunction properties. Schultz and Spivak~\cite{SchultzSpivak2019} extended the categorical data management perspective to temporal systems, showing that topos-theoretic methods can capture not only static schema correspondences but also dynamic, time-varying data.

\paragraph{Bidirectional transformations and lenses} The bidirectional transformation (BX) community has developed the theory of \emph{lenses}~\cite{JohnsonRosebrugh2016,DiskinXiongCzarnecki2011} to formalize pairs of transformations (get/put or forward/backward) satisfying round-trip laws. Johnson and Rosebrugh~\cite{JohnsonRosebrugh2016} gave a categorical account unifying set-based, delta-based, and edit-based lenses. Diskin et al.~\cite{DiskinXiongCzarnecki2011} extended this to delta lenses, which track changes rather than states.

\paragraph{Institutions} Goguen and Burstall's institutional framework~\cite{GoguenBurstall1992} provides a model-theoretic formalism for relating heterogeneous logical systems through signature morphisms, offering a general framework for specification and interoperability. Description logic-based approaches~\cite{BaaderCalvanese2003} provide formal foundations for ontological reasoning.

\paragraph{Limitations for interoperability}
While these categorical and logic-based approaches provide stronger foundations than ad hoc methods, they face concrete limitations for interoperability:
\begin{itemize}
    \item \textbf{Explicit mapping requirement.} Functorial data migration requires an explicit functor $F : \mathcal{C} \to \mathcal{D}$ between schema-categories---that is, the semantic correspondence must be specified in advance. When schemas are structurally heterogeneous (different numbers of entities, different levels of granularity, different decomposition choices), constructing this functor is precisely the hard problem.
    \item \textbf{No equivalence discovery.} The functorial approach does not provide a systematic method for \emph{discovering} that two schemas are semantically equivalent when their categorical presentations differ significantly.
    \item \textbf{Assumed transformations.} The lens framework assumes that the get and put functions are given; it provides laws to verify well-behavedness but does not address the problem of \emph{deriving} them from the schemas themselves.
    \item \textbf{No obstruction diagnosis.} None of these approaches offers a mechanism to identify \emph{which specific constraint or axiom} is responsible when two models fail to be equivalent. When a mapping fails, the cause is not diagnosed.
    \item \textbf{Limited adoption.} The level of abstraction required by these frameworks has limited their adoption in industrial settings, where pragmatic, tool-supported approaches are preferred.
\end{itemize}

\paragraph{The \emph{Toposes as Bridges} program}
The topos-theoretic approach used in this paper originates from Caramello's \emph{Toposes as Bridges} research program~\cite{Caramello2010,Caramello2017}. The central idea is that classifying toposes serve as unifying invariants: two theories presenting the same classifying topos are Morita-equivalent and therefore share the same semantic content, even if their syntactic presentations are radically different. This framework has produced significant results in pure mathematics, establishing unexpected connections between model theory, algebraic geometry, lattice theory, and proof theory~\cite{Caramello2017}. However, to the best of our knowledge, the program has not previously been instantiated on industrial data models, validated on engineering lifecycle scenarios, or connected to automated reasoning tools such as SMT solvers. Existing applications remain within mathematical logic; the step from abstract topos-theoretic results to machine-checkable engineering verification has not been taken. The present paper provides this first engineering instantiation: it shows that geometric theories can encode real lifecycle schemas, that bridge morphisms can capture industrial correspondence conditions (make-or-buy, repairability), and that SMT solving can operationalize the verification layer on concrete data. This makes the contribution not only methodological (a new verification workflow) but also foundational (a first industrial test of a significant mathematical framework).

\subsection{Research Gap and Paper Contribution}
\label{subsec:related-gap}

The central difficulty is not only to build mappings, but to qualify them. Engineering teams need to know which assumptions make a mapping semantically safe, which fragment is actually covered, and which constraint fails when coverage breaks down. This motivates the verification-oriented workflow introduced next: a symbolic AI pipeline that makes lifecycle assumptions explicit, tests them computationally, and returns either a validated bridge or an obstruction diagnosis.

Accordingly, the contribution of this paper is not another mapping language or runtime engine. It is a semantic-assurance workflow for lifecycle interoperability, combining knowledge representation, bridge specification, and SMT-based verification to identify verified fragments, diagnose unsupported ones, and make interoperability assumptions formally traceable before deployment.

Table~\ref{tab:notation} summarizes the notation used throughout the paper; Table~\ref{tab:comparison-methods} compares the proposed approach with existing interoperability methods against the requirements identified above.

\begin{table}[t]
\centering
\caption{Summary of notation used throughout the paper.}
\label{tab:notation}
\scriptsize
\begin{tabular}{ll}
\toprule
\textbf{Symbol} & \textbf{Meaning} \\
\midrule
$M_A, M_B, \ldots$ & Data models (UML, relational, JSON Schema) \\
$\mathbb{T}_A, \mathbb{T}_B, \ldots$ & Geometric theories associated with data models \\
$\mathcal{E}_{\mathbb{T}}$ & Classifying topos of theory $\mathbb{T}$ \\
$\mathcal{F}$ & A Grothendieck topos (target for models) \\
$F, G$ & Translation functors between model categories \\
$\varphi, \psi, \sigma, \ldots$ & Bridge morphisms connecting sorts across theories \\
FD & Functional dependency axiom \\
\texttt{sat} / \texttt{unsat} & Z3 solver verdicts (satisfiable / unsatisfiable) \\
\bottomrule
\end{tabular}
\end{table}

\begin{table}[t]
\centering
\caption{Comparison of interoperability approaches against key requirements identified in Sections~\ref{subsec:interop}--\ref{subsec:related-gap}. \checkmark = supported, $\circ$ = partial, -- = not supported. For the ``This paper'' column, \checkmark{} on formal equivalence guarantee is demonstrated at full strength on the pedagogical case (Proposition~\ref{prop:equiv}); the industrial case provides solver-backed verification of manually specified bridge fragments rather than automatic discovery of equivalence for complete schemas.}
\label{tab:comparison-methods}
\scriptsize
\resizebox{\textwidth}{!}{%
\begin{tabular}{lccccc}
\toprule
\textbf{Requirement} & \textbf{Schema matching} & \textbf{Ontology alignment} & \textbf{Categorical (functorial, lenses)} & \textbf{MDE / PLM-native} & \textbf{This paper} \\
\midrule
Formal equivalence guarantee & -- & -- & \checkmark & -- & \checkmark$^\dagger$ \\
Equivalence discovery & -- & $\circ$ & -- & -- & $\circ$ \\
Obstruction diagnosis & -- & -- & -- & -- & \checkmark \\
Bidirectional transformation & -- & $\circ$ & \checkmark & $\circ$ & \checkmark \\
Partial correspondence & -- & \checkmark & -- & -- & \checkmark \\
Property transfer & -- & $\circ$ & $\circ$ & -- & \checkmark \\
Tool maturity / adoption & High & Medium & Low & High & Low \\
\bottomrule
\multicolumn{6}{l}{\scriptsize $^\dagger$ Full strength on the pedagogical case; verified bridge fragments on the industrial case.}
\end{tabular}
}
\end{table}

%==============================================================================
\section{Engineering Problem and Verification Workflow}
\label{sec:workflow}
%==============================================================================

The target problem in this paper is semantic interoperability across lifecycle views that are operationally connected but structurally heterogeneous. In a typical product lifecycle management setting, an engineering Bill of Materials captures design intent, a manufacturing Bill of Materials captures process and production constraints, and a service Bill of Materials captures maintainability and field-support concerns. These views are not interchangeable representations of the same structure: they overlap only partially, and their correspondence often depends on explicit applicability conditions such as make-or-buy status or repairability.

The workflow proposed here is designed for this setting. Its purpose is to qualify candidate lifecycle mappings before deployment by turning informal interoperability assumptions into explicit formal objects that can be verified automatically. Rather than replacing operational transformation pipelines, the workflow acts as an upstream semantic-assurance layer that identifies verified bridgeable fragments, unsupported fragments, and localized obstructions.

\subsection{Lifecycle Interoperability Across Engineering, Manufacturing, and Service Bill-of-Materials Views}
\label{subsec:workflow-problem}

In the setting studied here, lifecycle interoperability is not a single one-to-one translation problem. Engineering, manufacturing, and service Bill-of-Materials views encode different operational semantics, and their overlap is often restricted to a core fragment rather than an entire enterprise schema. The practical engineering question is therefore not simply whether one can define a mapping, but whether the mapped fragment is semantically safe, what conditions delimit that fragment, and which constraint explains a failure when the bridge cannot be extended.

\subsection{Verification Workflow Overview}
\label{subsec:workflow-overview}

\begin{figure}
\centering
\begin{tikzpicture}[node distance=0.9cm, font=\scriptsize, >=Stealth]
    \node[draw, rounded corners, fill=blue!8, minimum width=6.5cm, align=center] (s1)
    {1. Extract schema signatures and constraints};
    \node[draw, rounded corners, fill=green!8, minimum width=6.5cm, align=center, below=of s1] (s2)
    {2. Build geometric theories and bridge axioms};
    \node[draw, rounded corners, fill=orange!10, minimum width=6.5cm, align=center, below=of s2] (s3)
    {3. Prove/diagnose Morita equivalence};
    \node[draw, rounded corners, fill=cyan!10, minimum width=6.5cm, align=center, below=of s3] (s4)
    {4. Validate with SMT solvers};
    \draw[->, thick] (s1) -- (s2);
    \draw[->, thick] (s2) -- (s3);
    \draw[->, thick] (s3) -- (s4);
\end{tikzpicture}
\caption{Compact interoperability workflow used in the study.}
\label{fig:workflow}
\end{figure}
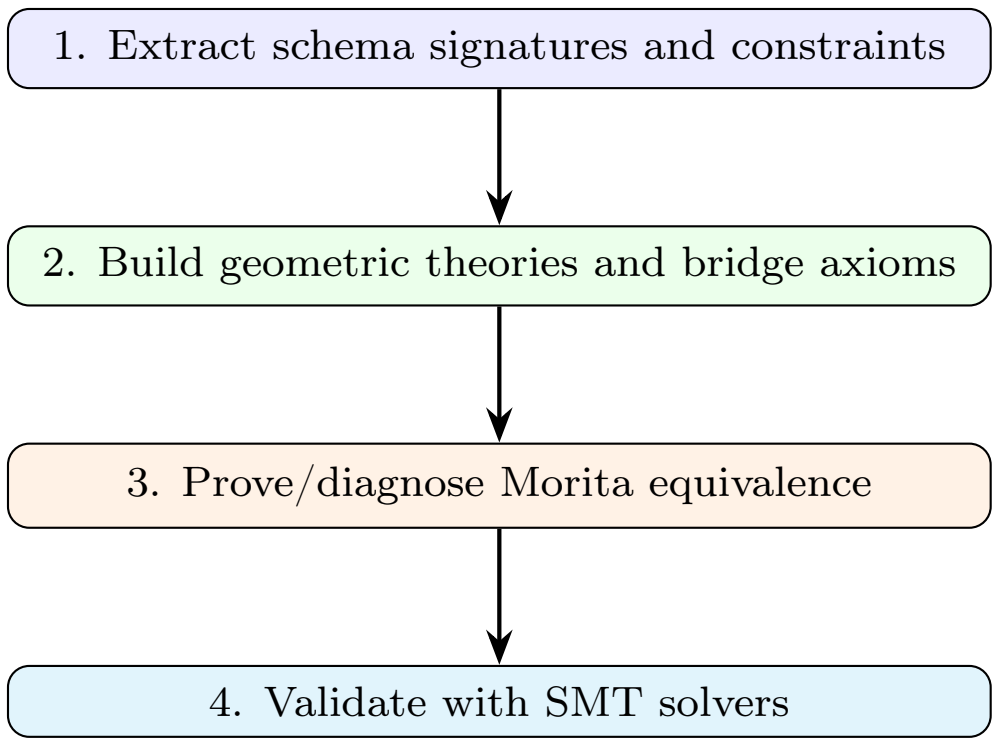

Figure~\ref{fig:workflow} summarizes the end-to-end process used in this paper and expected in deployment settings.

\subsection{Outputs for Mapping Qualification and Obstruction Diagnosis}
\label{subsec:workflow-outputs}

The workflow produces four engineering-facing outputs: a validated bridge specification on the supported fragment; a restricted bridge when only partial correspondence can be justified; an explicit obstruction report identifying the failing condition or axiom; and a traceability artifact linking each lifecycle mapping assumption to a solver verdict. These outputs are intended to support mapping qualification upstream of PLM, MES, service, and data-exchange toolchains.

\section{Formal Foundations of the Bridge Construction}
\label{sec:foundations}

The workflow above is operational in intent, but it relies on a precise formal basis. This section summarizes the mathematical ingredients needed to understand why the later verification results provide stronger guarantees than ad hoc solver consistency. Readers mainly interested in the engineering workflow may skim this section and return to the case studies.

\paragraph{Why topos theory and not first-order logic alone}
Before introducing the definitions, it is worth explaining why the framework uses topos theory rather than standard first-order model theory. The answer is threefold. First, classifying toposes guarantee that bridge compositions are well-founded: any chain of Morita equivalences yields a single common topos, so composing pairwise bridges (as in Section~\ref{subsec:composition}) is justified by the fact that equivalences of toposes compose. Second, the subtopos lattice provides a \emph{systematic} framework for partial correspondence (Section~\ref{subsec:meth-partial}): the graded analysis---maximal common quotient, minimal restoring extension, restricted bridge---arises from the lattice structure rather than from ad hoc theory comparison. Third, restricting to geometric logic is a design choice ensuring that bridges transfer to any topos-valued model category, not only to set-based models. Even in the industrial case, where full Morita equivalence is not claimed, the topos-theoretic framework disciplines the bridge construction and ensures that verified fragments can be composed and extended without re-proving the entire correspondence.

\subsection{Bridge Morphisms and Classifying Toposes}
\label{subsec:tab}

The \emph{Toposes as Bridges} methodology, introduced by Caramello~\cite{Caramello2010,Caramello2017}, reasons about semantic correspondence through \emph{classifying toposes}. A \emph{Grothendieck topos} is a category equivalent to the category of sheaves on a site. \emph{Geometric logic} is the fragment of infinitary first-order logic built from atomic formulas using $\wedge$, $\bigvee$, and $\exists$; a \emph{geometric theory} is a set of axioms $\forall \vec{x}.\; (\varphi(\vec{x}) \vdash \psi(\vec{x}))$ with geometric $\varphi, \psi$. To any geometric theory $\mathbb{T}$ one can associate a \emph{classifying topos} $\mathcal{E}_\mathbb{T}$ such that models of $\mathbb{T}$ in a topos $\mathcal{F}$ correspond bijectively to geometric morphisms $\mathcal{F} \to \mathcal{E}_\mathbb{T}$~\cite{MakkaiReyes1977,Johnstone2002}.

\begin{definition}[Morita equivalence]
\label{def:morita}
Two geometric theories $\mathbb{T}_1$ and $\mathbb{T}_2$ are \emph{Morita-equivalent} if their classifying toposes are equivalent ($\mathcal{E}_{\mathbb{T}_1} \simeq \mathcal{E}_{\mathbb{T}_2}$), which implies $\mathbb{T}_1\text{-}\mathrm{Mod}(\mathcal{F}) \simeq \mathbb{T}_2\text{-}\mathrm{Mod}(\mathcal{F})$ for every Grothendieck topos $\mathcal{F}$.
\end{definition}

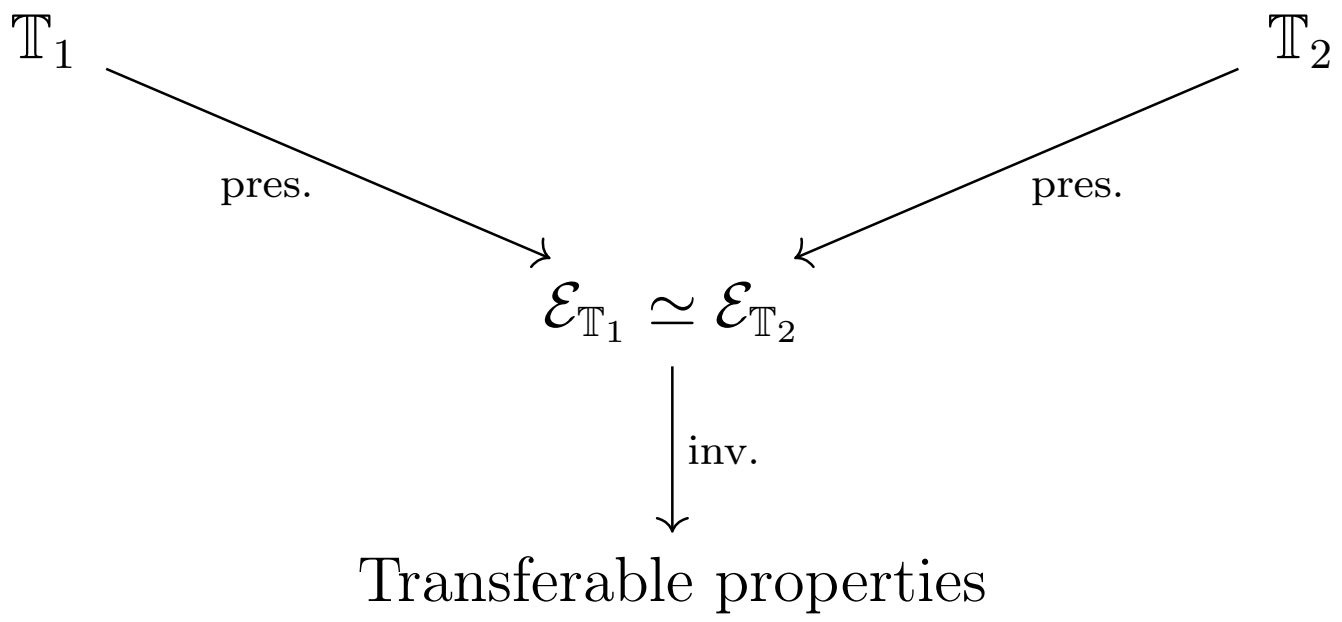
\begin{figure}
\centering
\begin{tikzcd}[column sep=large, row sep=large]
\mathbb{T}_1 \arrow[dr, "\text{pres.}"'] & & \mathbb{T}_2 \arrow[dl, "\text{pres.}"] \\
& \mathcal{E}_{\mathbb{T}_1} \simeq \mathcal{E}_{\mathbb{T}_2} \arrow[d, "\text{inv.}"] & \\
& \text{Transferable properties} &
\end{tikzcd}
\caption{The Toposes as Bridges principle: two theories presenting the same classifying topos enable transfer of properties.}
\label{fig:bridge-diagram}
\end{figure}

When two schemas induce Morita-equivalent theories, they share the same classifying topos and therefore equivalent model categories. The bridge is discovered at the level of semantics rather than imposed through an ad hoc schema mapping. The conceptual scheme is summarized in Figure~\ref{fig:bridge-diagram}.

\subsection{Geometric Theories for Data-Schema Representation}
\label{subsec:meth-theories}

The first step is to formalize each data model as a geometric theory over an appropriate signature. This follows the general idea of viewing database schemas as categories or logical theories~\cite{Spivak2012,SchultzSpivak2019,GoguenBurstall1992}.

Given a data model $M$ (expressed as a UML class diagram, an EXPRESS schema, a relational schema, a JSON Schema, or any structured representation), we associate a geometric theory $\mathbb{T}_M$ by the following construction:
\begin{enumerate}
    \item \textbf{Sorts.} Each entity type in $M$ becomes a sort in $\mathbb{T}_M$. Base data types (strings, numbers, dates) become additional sorts.
    \item \textbf{Function symbols.} Each attribute of an entity becomes a function symbol from the entity sort to the appropriate base sort. Each association or foreign-key reference between entities becomes a function symbol between entity sorts.
    \item \textbf{Axioms.} Integrity constraints are formalized as geometric sequents:
    \begin{itemize}
        \item \emph{Functional dependencies} become sequents of the form $a(x_1) = a(x_2) \vdash_{x_1, x_2} b(x_1) = b(x_2)$;
        \item \emph{Uniqueness/injectivity constraints} become sequents $f(x_1) = f(x_2) \vdash_{x_1, x_2} x_1 = x_2$;
        \item \emph{Referential completeness} becomes sequents $\top \vdash_y \exists x.\; g(x) = y$;
        \item \emph{Totality constraints} are implicit in the use of function symbols.
    \end{itemize}
\end{enumerate}

\begin{remark}[Geometric expressibility]
Not all data model constraints are geometric. Universal negation (``no part has mass zero'') is geometric when phrased as $\mathsf{mass}(p) = 0 \vdash_p \bot$. Finite enumeration constraints ($\mathsf{status} \in \{a, b, c\}$) are geometric via finite disjunction. However, upper cardinality bounds and counting constraints generally require approximation or encoding via Skolem functions. In the industrial case study (Section~\ref{sec:case-industrial}), all 33~axioms are geometric sequents, covering injectivity, functional dependencies, surjectivity, conditional surjectivity, and enumeration constraints.
\end{remark}

\subsection{Morita Equivalence as the Strongest Verification Case}
\label{subsec:meth-morita}

Given two geometric theories $\mathbb{T}_1$ (associated with model $M_A$) and $\mathbb{T}_2$ (associated with model $M_B$), the strongest verification question is whether they are Morita-equivalent. The workflow then proceeds as follows:

\begin{enumerate}
    \item \textbf{Identify sort correspondences.} Determine how each sort in $\mathbb{T}_2$ corresponds to a sort or a \emph{derived construction} in $\mathbb{T}_1$ (and vice versa). A sort in $\mathbb{T}_2$ may correspond to an image, a quotient, or a subset definable by geometric formulas in $\mathbb{T}_1$.
    \item \textbf{Identify function symbol correspondences.} Determine how each function symbol in $\mathbb{T}_2$ corresponds to a function or \emph{composition of functions} in $\mathbb{T}_1$. This step captures structural differences (e.g., an attribute in one model may correspond to a composition through a foreign key in the other).
    \item \textbf{Verify axiom compatibility.} Check that the axioms of $\mathbb{T}_1$ ensure the well-definedness of the constructions in step~1, and vice versa. This is the critical step: it identifies which axioms are \emph{necessary} for the correspondence to hold.
    \item \textbf{Construct functors.} Build a \emph{flattening} functor $F : \mathbb{T}_2\text{-}\mathrm{Mod}(\mathcal{F}) \to \mathbb{T}_1\text{-}\mathrm{Mod}(\mathcal{F})$ and a \emph{granularization} functor $G : \mathbb{T}_1\text{-}\mathrm{Mod}(\mathcal{F}) \to \mathbb{T}_2\text{-}\mathrm{Mod}(\mathcal{F})$ that realize the correspondences identified above.
    \item \textbf{Verify natural isomorphisms.} Show that $F \circ G \cong \mathrm{Id}$ and $G \circ F \cong \mathrm{Id}$, establishing the equivalence of model categories.
\end{enumerate}

If the equivalence fails, the methodology identifies the missing axiom(s) as the obstruction. This diagnostic capability is a distinctive feature of the topos-theoretic approach.

\begin{remark}[Definitional extensions]
A key technical tool is the notion of \emph{definitional extension}: if a sort in $\mathbb{T}_2$ is definable from the signature of $\mathbb{T}_1$ using geometric formulas, then adding this sort does not change the classifying topos. Following Caramello~\cite[Chapter~2]{Caramello2017}, definitional extensions preserve classifying toposes, establishing Morita equivalence.
\end{remark}

\subsection{Bridge Morphisms and Semantic Correspondence}
\label{subsec:meth-mediator}

When Morita equivalence is established, the common classifying topos $\mathcal{E} \simeq \mathcal{E}_{\mathbb{T}_1} \simeq \mathcal{E}_{\mathbb{T}_2}$ becomes the structural mediator. It contains a \emph{generic model} $U$ such that:
\begin{itemize}
    \item every concrete model of $\mathbb{T}_1$ (resp.\ $\mathbb{T}_2$) in $\mathbf{Set}$ corresponds to a geometric morphism $\mathbf{Set} \to \mathcal{E}$;
    \item transformations between models are entirely determined by the internal structure of $\mathcal{E}$;
    \item every topos-theoretic invariant computed on $\mathcal{E}$ transfers automatically between the two theories.
\end{itemize}

This level of abstraction guarantees that the transformations are \emph{correct by construction}: they preserve every property expressible in geometric logic~\cite{Caramello2017}. It also explains why the framework supports more than translation alone: once a common classifying topos has been identified, one can derive new equivalent presentations, analyze partial overlap through subtoposes, and transfer validated constraints between presentations.

Concretely, the bridge between two Morita-equivalent theories is realized by a pair of interpretation functors:
\[
F : \mathbb{T}_2\text{-}\mathrm{Mod}(\mathbf{Set}) \rightleftarrows \mathbb{T}_1\text{-}\mathrm{Mod}(\mathbf{Set}) : G
\]
satisfying $F \circ G \cong \mathrm{Id}$ and $G \circ F \cong \mathrm{Id}$. The functor $F$ performs \emph{flattening} (composing accessors through references) while $G$ performs \emph{granularization} (extracting entities from constraints). In practice, the methodology combines two forms of evidence: a mathematical proof at the level of geometric theories, and SMT-based checks that test consistency, round trips, and obstruction cases on explicit encodings.

Note on scope: the pedagogical case study below includes an explicit Morita-equivalence proof; the industrial case study is more modest, presenting bridge theories and verified correspondences between selected fragments with obstruction analysis and round-trip checks. In that setting, witness functions and inverse-looking notations are abbreviations used in the bridge specification and SMT encoding, not a complete proof that the full industrial theories are Morita-equivalent in the sense of Definition~\ref{def:morita}.
\label{rem:industrial-scope}

\subsection{Partial Correspondence and Property Transfer}
\label{subsec:meth-partial}

When two theories are \emph{not} Morita-equivalent, the subtopos lattice of the classifying topos provides a graded analysis of their correspondence~\cite{Caramello2017}. Since subtoposes are in bijection with quotient theories, one can identify: (i)~the \emph{maximal common quotient}---the weakest quotient of $\mathbb{T}_1$ (obtained by adding axioms, i.e.\ the largest subtopos of $\mathcal{E}_{\mathbb{T}_1}$) that is Morita-equivalent to $\mathbb{T}_2$, when it exists, capturing maximal semantic overlap; (ii)~the \emph{minimal restoring extension}---the smallest axiom set closing the interoperability gap; and (iii)~a \emph{restricted bridge} covering only the sub-signature on which the theories agree. This yields a structured view of where the models agree, where they diverge, and what is needed to close the gap.
\label{subsec:meth-transfer}

Conversely, when two theories \emph{are} Morita-equivalent, every topos-theoretic invariant of the common classifying topos transfers automatically between them~\cite{Caramello2010,Caramello2017}. A structural property that holds trivially in one presentation may correspond to a non-trivial axiom in the other; derived constraints transfer in both directions via the equivalence functors $F$ and $G$. In industrial practice, this means that validation results obtained in one system's data model need not be re-established from scratch after migration to an equivalent model.

%==============================================================================
\section{Case Study 1: Pedagogical Verification on a Part--Material Model}
\label{sec:case-pedagogical}
%==============================================================================

With the workflow defined, we now apply it to a deliberately small case where the full argument---equivalence proof, obstruction diagnosis, property transfer, and SMT validation---can be carried through explicitly. The value of this section is methodological: it establishes what counts as a complete bridge analysis, so that the reader can assess the industrial case (Section~\ref{sec:case-industrial}) against a fully worked reference.

\subsection{Problem Setup}
\label{subsec:twoparts}

We consider two representations of the \emph{Part} concept in an industrial engineering context, with particular attention to how material properties are represented. The first model corresponds to a denormalized PDM export where material properties are inlined as direct part attributes. The second corresponds to a normalized, STEP-like schema where material is factored out as a separate entity. Python implementations using the Pydantic library are listed in \ref{app:models}.

\subsubsection[Denormalized model (M\_A)]{Denormalized model ($M_A$)}

\begin{figure}
\centering
\begin{tikzpicture}[
    class/.style={draw, rectangle, minimum width=3.5cm, font=\scriptsize},
    every node/.style={font=\scriptsize}
]
    \node[class, fill=blue!8] (part) {
        \begin{tabular}{c}
            \textbf{Part} \\
            \hline
            pid : String \\
            pname : String \\
            mat\_desig : String \\
            mat\_density : Real \\
            mass : Real \\
            manufacturer : String \\
        \end{tabular}
    };
\end{tikzpicture}
\caption{UML class diagram of the denormalized model $M_A$.}
\label{fig:uml-flat}
\end{figure}
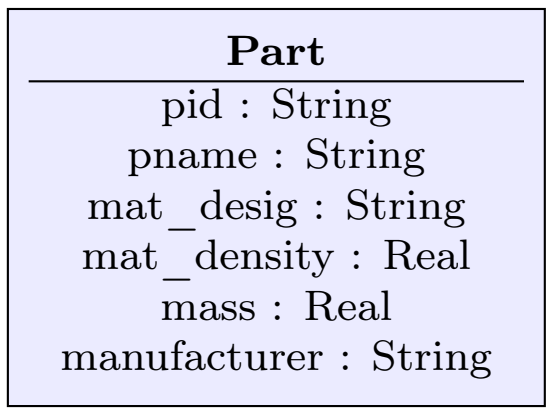

The first model defines the part as a single entity whose attributes include both part-specific properties and material properties as direct attributes. The class diagram is shown in Figure~\ref{fig:uml-flat}.

This model carries an implicit \textbf{functional dependency} constraint:
\begin{multline*}
\forall p_1, p_2.\; \mathsf{mat\_desig}(p_1) = \mathsf{mat\_desig}(p_2) \\ \Rightarrow\; \mathsf{mat\_density}(p_1) = \mathsf{mat\_density}(p_2)
\end{multline*}
This captures the physical fact that density is a property of the material, not of the individual part. In database theory, this functional dependency signals that the model is not in third normal form.

\subsubsection[Normalized model (M\_B)]{Normalized model ($M_B$)}

\begin{figure}
\centering
\begin{tikzpicture}[
    class/.style={draw, rectangle, minimum width=2.8cm, font=\scriptsize},
    every node/.style={font=\scriptsize},
    >=Stealth
]
    \node[class, fill=blue!8] (part) {
        \begin{tabular}{c}
            \textbf{Part} \\
            \hline
            pid : String \\
            pname : String \\
            mass : Real \\
            manufacturer : String \\
        \end{tabular}
    };
    \node[class, fill=green!8, right=2cm of part] (mat) {
        \begin{tabular}{c}
            \textbf{Material} \\
            \hline
            designation : String \\
            density : Real \\
        \end{tabular}
    };
    \draw[->, thick] (part) -- node[above] {\scriptsize part\_mat} (mat);
\end{tikzpicture}
\caption{UML class diagram of the normalized model $M_B$.}
\label{fig:uml-normalized}
\end{figure}
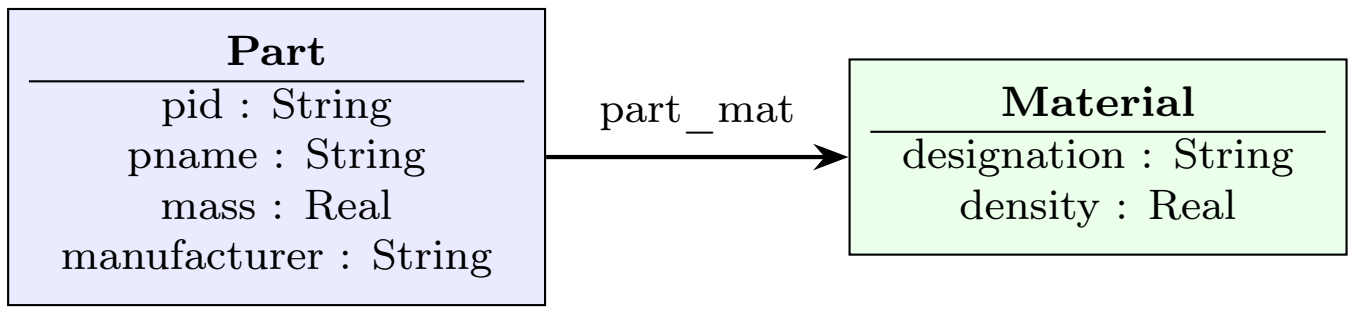

The second model factors the material out as a first-class entity with its own identity, referenced by the part via a foreign-key-like association. The class diagram is shown in Figure~\ref{fig:uml-normalized}.

This model carries two key axioms: \textbf{injectivity of designation} ($\mathsf{designation}(m_1) = \mathsf{designation}(m_2) \Rightarrow m_1 = m_2$) and \textbf{surjectivity of part\_mat} ($\forall m.\; \exists p.\; \mathsf{part\_mat}(p) = m$).

\subsubsection{The interoperability problem}

These two models represent the same domain concept but with qualitatively different structures. The difference involves \emph{entity extraction} (the Material entity in $M_B$ has no counterpart as an entity in $M_A$), \emph{composition through an intermediate entity} (material designation in $M_A$ becomes $\mathsf{designation} \circ \mathsf{part\_mat}$ in $M_B$), and \emph{structural enforcement of a constraint} (the functional dependency in $M_A$ is enforced structurally by the normalization in $M_B$). The structural correspondence is summarized in Table~\ref{tab:comparison}.

\begin{table}[t]
\centering
\caption{Structural comparison of the models.}
\label{tab:comparison}
\scriptsize
\begin{tabular}{llll}
\toprule
\textbf{Attribute} & \textbf{Type} & \textbf{$M_A$} & \textbf{$M_B$} \\
\midrule
Part id & Str & $\mathsf{pid}_A$ & $\mathsf{pid}_B$ \\
Part name & Str & $\mathsf{pname}_A$ & $\mathsf{pname}_B$ \\
Mat.\ desig. & Str & $\mathsf{mat\_desig}_A$ & $\mathsf{desig} \circ \mathsf{p\_mat}$ \\
Mat.\ density & Real & $\mathsf{mat\_dens}_A$ & $\mathsf{dens} \circ \mathsf{p\_mat}$ \\
Mass & Real & $\mathsf{mass}_A$ & $\mathsf{mass}_B$ \\
Manufacturer & Str & $\mathsf{manuf}_A$ & $\mathsf{manuf}_B$ \\
\bottomrule
\end{tabular}
\end{table}

The Part--Material model is intentionally simple, but it isolates the essential mechanisms that will later reappear in the industrial setting: derived entities, composed access paths, and explicit obstruction diagnosis. Section~\ref{sec:case-industrial} scales the same logic to three BOM systems and a strictly weaker claim profile.

\subsection{Theory Construction and Bridge Instantiation}
\label{subsec:instantiation}

We now instantiate each step of the workflow on the Part--Material model, so that the later industrial case can refer back to a complete worked example rather than to an abstract recipe.

\subsubsection{Geometric theories (Section~\ref{subsec:meth-theories} applied)}

\paragraph{Theory $\mathbb{T}_A$ (denormalized model).}
The signature of $\mathbb{T}_A$ comprises:
\begin{itemize}
    \item \emph{sorts}: $\mathsf{Part}$, $\mathsf{String}$, $\mathsf{Real}$;
    \item \emph{function symbols}:\\
    $\mathsf{pid}_A, \mathsf{pname}_A, \mathsf{mat\_desig}_A, \mathsf{manuf}_A : \mathsf{Part} \to \mathsf{String}$;\\
    $\mathsf{mat\_density}_A, \mathsf{mass}_A : \mathsf{Part} \to \mathsf{Real}$;
    \item \emph{axiom} (functional dependency):
    \begin{multline*}
    \mathsf{mat\_desig}_A(p_1) = \mathsf{mat\_desig}_A(p_2) \\ \vdash_{p_1, p_2}\; \mathsf{mat\_density}_A(p_1) = \mathsf{mat\_density}_A(p_2)
    \end{multline*}
\end{itemize}

\paragraph{Theory $\mathbb{T}_B$ (normalized model).}
The signature of $\mathbb{T}_B$ comprises:
\begin{itemize}
    \item \emph{sorts}: $\mathsf{Part}$, $\mathsf{Material}$, $\mathsf{String}$, $\mathsf{Real}$;
    \item \emph{function symbols}:
    $\mathsf{pid}_B, \mathsf{pname}_B, \mathsf{manuf}_B : \mathsf{Part} \to \mathsf{String}$; \;
    $\mathsf{part\_mat} : \mathsf{Part} \to \mathsf{Material}$; \;
    $\mathsf{mass}_B : \mathsf{Part} \to \mathsf{Real}$; \;
    $\mathsf{designation} : \mathsf{Material} \to \mathsf{String}$; \;
    $\mathsf{density} : \mathsf{Material} \to \mathsf{Real}$;
    \item \emph{axioms}:
    \begin{enumerate}
        \item Injectivity of designation:\\ $\mathsf{designation}(m_1) = \mathsf{designation}(m_2) \vdash_{m_1, m_2} m_1 = m_2$
        \item Surjectivity of part\_mat:\\ $\top \vdash_m \exists p{:}\mathsf{Part}.\; \mathsf{part\_mat}(p) = m$
    \end{enumerate}
\end{itemize}

The injectivity axiom ensures that \textsf{Material} objects are uniquely identified by their designation; the surjectivity axiom ensures that every material is reachable from the part sort, which is needed for the round trip $G \circ F \cong \mathrm{Id}$. Both are geometric sequents.

\subsubsection{Morita equivalence (Section~\ref{subsec:meth-morita} applied)}

\begin{proposition}[Conditional equivalence of model categories]
\label{prop:equiv}
For every Grothendieck topos $\mathcal{F}$, there exists an equivalence of categories
$\Phi : \mathbb{T}_B\text{-}\mathrm{Mod}(\mathcal{F}) \xrightarrow{\;\sim\;} \mathbb{T}_A\text{-}\mathrm{Mod}(\mathcal{F})$.
This equivalence depends essentially on both the functional dependency axiom in $\mathbb{T}_A$ and the injectivity/surjectivity axioms in $\mathbb{T}_B$.
\end{proposition}

\noindent\emph{Proof sketch.} A flattening functor $F$ composes material attributes through references ($\mathsf{mat\_desig}_A^{F(M)} \coloneqq \mathsf{designation}^M \circ \mathsf{part\_mat}^M$); a granularization functor $G$ constructs the Material sort as the image of $\mathsf{mat\_desig}_A$ (well-defined by the FD axiom). Both round trips $F \circ G \cong \mathrm{Id}$ and $G \circ F \cong \mathrm{Id}$ follow from injectivity and surjectivity. The topos-theoretic justification uses the fact that $\mathbb{T}_A$ and $\mathbb{T}_B$ admit a common definitional extension, and definitional extensions preserve classifying toposes~\cite[Chapter~2]{Caramello2017}. The full proof is given in \ref{app:proof}.

Without the FD axiom, the functor $G$ is not well-defined, $\mathbb{T}_A$ admits models with no counterpart in $\mathbb{T}_B$ (e.g., two parts with ``AISI~304'' at different densities), and the theories are not Morita-equivalent. The framework precisely diagnoses this obstruction.

\subsubsection{Bridge and translation morphisms (Section~\ref{subsec:meth-mediator} applied)}

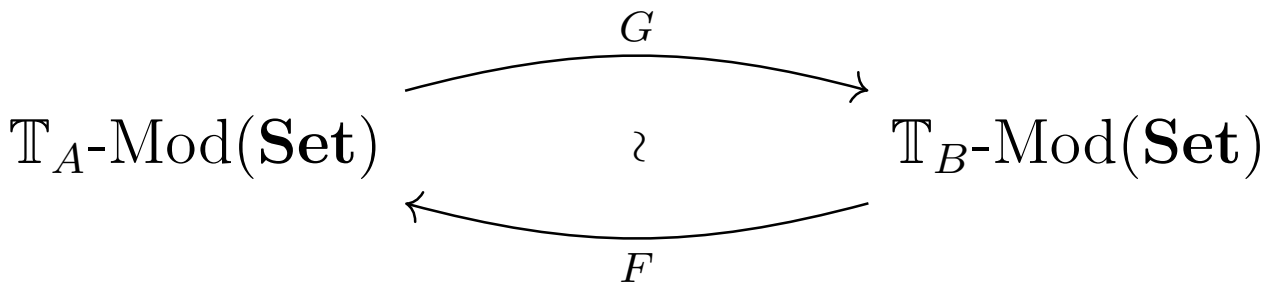
\begin{figure}
\centering
\begin{tikzcd}[column sep=3cm]
\mathbb{T}_A\text{-}\mathrm{Mod}(\mathbf{Set})
    \arrow[r, bend left=15, "G"{name=G}]
& \mathbb{T}_B\text{-}\mathrm{Mod}(\mathbf{Set})
    \arrow[l, bend left=15, "F"{name=F}]
    \arrow[phantom, from=G, to=F, "\scriptstyle\sim" rotate=-90]
\end{tikzcd}
\caption{Translation functors: $F$ (flattening) and $G$ (granularization).}
\label{fig:functors}
\end{figure}

The common classifying topos $\mathcal{E} \simeq \mathcal{E}_{\mathbb{T}_A} \simeq \mathcal{E}_{\mathbb{T}_B}$ serves as mediator. The translation functors are shown in Figure~\ref{fig:functors}.

\noindent The bridge axioms are expressed as:
\[
\forall p.\; \begin{cases}
\mathsf{pid}_A(p) = \mathsf{pid}_B(p) \\
\mathsf{pname}_A(p) = \mathsf{pname}_B(p) \\
\mathsf{mat\_desig}_A(p) = \mathsf{designation}(\mathsf{part\_mat}(p)) \\
\mathsf{mat\_density}_A(p) = \mathsf{density}(\mathsf{part\_mat}(p)) \\
\mathsf{mass}_A(p) = \mathsf{mass}_B(p) \\
\mathsf{manuf}_A(p) = \mathsf{manuf}_B(p)
\end{cases}
\]

Note the non-trivial structure of the third and fourth conjuncts: the material attributes in $\mathbb{T}_A$ correspond to \emph{compositions} through the intermediate \textsf{Material} entity in $\mathbb{T}_B$.

\subsubsection{Partial correspondence and property transfer}

When the FD axiom is removed from $\mathbb{T}_A$ (yielding $\mathbb{T}_{A'}$), the equivalence breaks. The subtopos lattice of $\mathcal{E}_{\mathbb{T}_{A'}}$ identifies $\mathcal{E}_{\mathbb{T}_A}$ as the maximal subtopos equivalent to $\mathcal{E}_{\mathbb{T}_B}$, and the FD as the \emph{minimal restoring extension}---a single geometric sequent that is both necessary and sufficient to close the gap. Alternatively, a \emph{restricted bridge} omitting density preserves five of six attributes without the FD.

Property transfer operates in both directions. In $\mathbb{T}_B$, the normalization structurally guarantees that parts sharing a material have the same density (a tautology). Through the bridge, this transfers to $\mathbb{T}_A$ as the FD axiom---revealing that the FD is not an independent constraint but the image of a structural tautology. Conversely, the FD from $\mathbb{T}_A$ forces density coherence in $\mathbb{T}_B$ (a strictly weaker property than injectivity). This bidirectional transfer is a concrete instance of the bridge principle.

\subsection{SMT-Based Validation}
\label{subsec:smt}

For the method to be practically useful, the mathematical reasoning must be reproducible by machine. We complement the formal arguments with Satisfiability Modulo Theories (SMT) solving. We use Z3~\cite{Z3} through its Python binding; the encodings could in principle be ported to CVC5~\cite{CVC5}. The encoding declares uninterpreted sorts for entity types, defines function symbols for theory signatures, and asserts axioms as universally quantified constraints. Z3 is used in two modes: \emph{property verification} (satisfiability/unsatisfiability queries for consistency, round-trip, and obstruction checks) and \emph{declarative transformation} (injecting concrete data and solving for the target representation).

The Z3 scripts are listed in \ref{app:models}. The next section scales the same logic to three BOM systems and a strictly weaker claim profile: conditional and fragmentary correspondence rather than full equivalence.

%==============================================================================
\section{Case Study 2: Semantic Interoperability Across Engineering, Manufacturing, and Service Bill-of-Materials Views}
\label{sec:case-industrial}
%==============================================================================

The main engineering application considered in this paper is interoperability across engineering, manufacturing, and service Bill-of-Materials views. For brevity, the remainder of this section refers to them as the engineering BOM (eBOM), manufacturing BOM (mBOM), and service BOM (sBOM). This problem is central to digital-thread initiatives because product information must circulate across lifecycle stages without losing the assumptions that make it actionable in each downstream context. In practice, however, these lifecycle views encode different operational semantics: design emphasizes intended structure and material properties, manufacturing emphasizes routings, resources, and sourcing decisions, and service emphasizes maintainability, spare support, and failure behavior~\cite{Hedberg2016,Zhang2024DigitalThread,Acharya2024,Lu2020,Grieves2017}.

The objective of this case study is therefore more practical than the pedagogical equivalence proof of Section~\ref{sec:case-pedagogical}. The aim is to verify bridgeable fragments across heterogeneous lifecycle views, identify the conditions under which these bridges are valid, and localize the exact reason when a candidate lifecycle correspondence falls outside that verified scope.

\subsection{Industrial Motivation and Scope}
\label{subsec:bom-challenge}

A modern aerospace product (e.g., a turbine engine module) is typically described by three structurally heterogeneous BOM systems, each maintained by a different organizational function:

\begin{itemize}
    \item \textbf{eBOM} (Engineering BOM, from the CAD/PDM system): the \emph{functional} view. Contains designed parts with engineering attributes (material, mass, tolerances), organized in assembly hierarchies, and subject to engineering change management.
    \item \textbf{mBOM} (Manufacturing BOM, from the MES/ERP system): the \emph{process} view. Contains manufactured items with routing steps, workstations, raw materials, suppliers, and quality checkpoints. The key structural difference is the introduction of the \texttt{make\_or\_buy} attribute: only ``make'' items have routing steps.
    \item \textbf{sBOM} (Service BOM, from the maintenance system): the \emph{maintainability} view. Contains serviceable units with MTBF data, maintenance tasks, failure modes, and spare part kits. The key condition is \texttt{is\_repairable}: only repairable units have associated maintenance tasks.
\end{itemize}

Compared with the Part/Material example, this setting introduces three additional difficulties:
\begin{enumerate}
    \item \textbf{Conditional correspondence}: the verified correspondence between $\mathbb{T}_E$ and $\mathbb{T}_M$ is restricted to items with $\mathsf{make\_or\_buy} = \mathsf{make}$; the correspondence between $\mathbb{T}_M$ and $\mathbb{T}_S$ is restricted to items with $\mathsf{is\_repairable} = \mathsf{true}$.
    \item \textbf{Entity restructuring}: a DesignPart in the eBOM becomes a ManufacturedItem \emph{plus} RoutingSteps in the mBOM, and a ServiceableUnit \emph{plus} MaintenanceTasks in the sBOM.
    \item \textbf{Multi-model composition}: the two pairwise bridges must compose to yield a transitive correspondence $\mathbb{T}_E \leftrightarrow \mathbb{T}_S$ on the bridgeable fragment.
\end{enumerate}

\subsection{Theory Construction for Engineering, Manufacturing, and Service Views}
\label{subsec:three-theories}

Following the methodology of Section~\ref{subsec:meth-theories}, we formalize each BOM system as a geometric theory. The point is not to encode every enterprise concern, but to isolate a fragment rich enough to test conditional correspondence, bridge composition, and obstruction diagnosis. Table~\ref{tab:three-theories-summary} summarizes the three theories.

\begin{table}[t]
\centering
\caption{Summary of the three geometric theories.}
\label{tab:three-theories-summary}
\scriptsize
\begin{tabular}{lcccl}
\toprule
\textbf{Theory} & \textbf{Sorts} & \textbf{Functions} & \textbf{Axioms} & \textbf{Domain} \\
\midrule
$\mathbb{T}_E$ (eBOM) & 6 & 26 & 11 & Design \\
$\mathbb{T}_M$ (mBOM) & 6 & 32 & 12 & Manufacturing \\
$\mathbb{T}_S$ (sBOM) & 4 & 19 & 10 & Service \\
\midrule
\textbf{Total} & \textbf{16} & \textbf{77} & \textbf{33} & \\
\bottomrule
\end{tabular}
\end{table}

\noindent The 33~axioms are \emph{theory-internal} constraints. Each SMT verification instance additionally includes bridge axioms (11 for $\mathbb{T}_E \leftrightarrow \mathbb{T}_M$, 12 for $\mathbb{T}_M \leftrightarrow \mathbb{T}_S$) and enumeration constants, bringing the total axiom count in a composed verification instance to 63 (Table~\ref{tab:z3-composition}).

\subsubsection[Theory T\_E (Engineering BOM)]{Theory $\mathbb{T}_E$ (Engineering BOM)}

The signature of $\mathbb{T}_E$ comprises six entity sorts:
$\mathsf{DesignPart}$, $\mathsf{EngMaterial}$, $\mathsf{Assembly}$,
$\mathsf{AssemblyUsage}$, $\mathsf{Tolerance}$, and $\mathsf{EngChange}$,
together with base types $\mathsf{Str}$, $\mathsf{Re}$, and $\mathsf{Nat}$.

The 26~function symbols encode attributes and references:
\begin{itemize}
    \item $\mathsf{dp\_id}, \mathsf{dp\_name}, \mathsf{dp\_revision} :
    \mathsf{DesignPart} \to \mathsf{Str}$; $\mathsf{dp\_mass} :
    \mathsf{DesignPart} \to \mathsf{Re}$
    \item $\mathsf{dp\_mat\_ref} :
    \mathsf{DesignPart} \to \mathsf{EngMaterial}$; $\mathsf{em\_designation} :
    \mathsf{EngMaterial} \to \mathsf{Str}$;
    $\mathsf{em\_density}, \mathsf{em\_yield\_strength} :
    \mathsf{EngMaterial} \to \mathsf{Re}$
    \item Assembly, usage, tolerance, and change symbols (defined in \texttt{theories\_ebom\_mbom\_sbom.py}, \ref{app:models})
\end{itemize}

The 11~axioms include injectivity constraints
(TE-1: $\mathsf{dp\_id}$ identifies parts; TE-2:
$\mathsf{em\_designation}$ identifies materials), functional dependencies
(TE-3: designation $\to$ density; TE-4: designation $\to$ yield strength),
surjectivity (TE-5: every material is referenced), and enumeration
constraints (TE-11: engineering change status $\in
\{\mathsf{proposed}, \mathsf{approved}, \mathsf{implemented}\}$).

\subsubsection[Theory T\_M (Manufacturing BOM)]{Theory $\mathbb{T}_M$ (Manufacturing BOM)}

The signature of $\mathbb{T}_M$ comprises six entity sorts:
\begin{center}
\small
$\mathsf{ManufItem}$, $\mathsf{RawMaterial}$, $\mathsf{Supplier}$,
$\mathsf{RoutingStep}$, $\mathsf{Workstation}$, and $\mathsf{QualityCP}$.
\end{center}
The 32~function symbols include
$\mathsf{mi\_make\_or\_buy} : \mathsf{ManufItem} \to \mathsf{Str}$,
$\mathsf{rs\_cycle\_time} : \mathsf{RoutingStep} \to \mathsf{Re}$,
and supplier lead times.

The 12~axioms include a critical conditional surjectivity axiom:
\begin{equation}
\label{eq:make-surj}
\begin{aligned}
\mathsf{mi\_make\_or\_buy}(mi) &= \mathsf{make} \\
&\vdash_{mi}\; \exists rs.\; \mathsf{rs\_item\_ref}(rs) = mi
\end{aligned}
\end{equation}
This axiom states that every ``make'' item has at least one routing step.
Items with $\mathsf{make\_or\_buy} = \mathsf{buy}$ have no such guarantee:
they are purchased from suppliers and have no internal manufacturing process.
This conditional surjectivity is a geometric sequent and represents a
pattern ubiquitous in industrial data models.

\subsubsection[Theory T\_S (Service BOM)]{Theory $\mathbb{T}_S$ (Service BOM)}

The signature of $\mathbb{T}_S$ comprises four entity sorts: $\mathsf{ServUnit}$, $\mathsf{SpareKit}$, $\mathsf{MaintTask}$, and $\mathsf{FailureMode}$. The $\mathsf{su\_is\_repairable}$ attribute plays a role analogous to $\mathsf{make\_or\_buy}$:
\begin{equation}
\label{eq:repairable-surj}
\mathsf{su\_is\_repairable}(su) = \mathsf{true} \;\vdash_{su}\; \exists mt.\; \mathsf{mt\_su\_ref}(mt) = su
\end{equation}
Only repairable units have maintenance tasks. Non-repairable units are replaced wholesale, with no repair procedure.

\subsubsection{Consistency verification}

All three theories are verified consistent (Z3: \texttt{sat}) and admit non-trivial models with multiple entities and distinct identifiers. The Z3 encoding uses 18~shared enumeration constants across 6~enumerations, ensuring type safety across theory boundaries. Table~\ref{tab:aerospace-parts} lists the curated aerospace parts used for verification across all three bridges.

\begin{table}[t]
\centering
\caption{Aerospace parts used in the industrial case study.}
\label{tab:aerospace-parts}
\scriptsize
\begin{tabular}{llllrl}
\toprule
\textbf{Part ID} & \textbf{Name} & \textbf{Material} & \textbf{Density (g/cm$^3$)} & \textbf{Mass} & \textbf{Make/Buy} \\
\midrule
TRB-BLD-001 & HPT Blade & Inconel 718 & 8.19 & 0.34\,kg & make \\
BRG-HSG-042 & Bearing Housing & AISI 304 & 7.93 & 2.45\,kg & make \\
WHL-FLG-007 & Wheel Flange & Ti-6Al-4V & 4.43 & 1.82\,kg & make \\
FAN-DSK-003 & Fan Disk & Ti-6Al-4V & 4.43 & 12.60\,kg & make \\
ORS-SL-099 & O-Ring Seal & Viton FKM & 1.80 & 0.02\,kg & buy \\
\bottomrule
\end{tabular}
\end{table}

\subsection[Bridge T\_E to T\_M: engineering to manufacturing]{Bridge Verification from eBOM to mBOM}
\label{subsec:bridge-em}

Following the methodology of Section~\ref{subsec:meth-morita}, we construct the bridge between engineering and manufacturing models.

\subsubsection{Sort correspondences (bridge morphisms)}

Three bridge morphisms connect the entity sorts:
\begin{align}
\varphi &: \mathsf{DesignPart} \to \mathsf{ManufItem} \label{eq:phi} \\
\psi &: \mathsf{EngMaterial} \to \mathsf{RawMaterial} \label{eq:psi} \\
\sigma &: \mathsf{DesignPart} \to \mathsf{RoutingStep} \quad \text{(Skolem witness)} \label{eq:sigma}
\end{align}
The morphism $\varphi$ maps design parts to manufactured items; $\psi$ maps engineering materials to raw materials; and $\sigma$ is an explicit witness function used in the bridge specification for the existential in axiom~\eqref{eq:make-surj}---for each ``make'' design part, $\sigma$ selects a representative routing step.

\subsubsection{Bridge axioms}

The bridge comprises 11~axioms (B1--B11) connecting function symbols across theories. Table~\ref{tab:bridge-em} lists a representative selection:

\begin{table}[t]
\centering
\caption{Bridge axioms $\mathbb{T}_E \leftrightarrow \mathbb{T}_M$ (selection).}
\label{tab:bridge-em}
\scriptsize
\resizebox{\textwidth}{!}{%
\begin{tabular}{lP{12cm}}
\toprule
\textbf{Axiom} & \textbf{Content} \\
\midrule
B1 & $\mathsf{dp\_id}(p) = \mathsf{mi\_item\_id}(\varphi(p))$ \quad (identifier preservation) \\
B2 & $\mathsf{dp\_name}(p) = \mathsf{mi\_item\_name}(\varphi(p))$ \\
B3 & $\psi(\mathsf{dp\_mat\_ref}(p)) = \mathsf{rs\_consumed\_mat}(\sigma(p))$ \quad (material coherence) \\
B5 & $\mathsf{em\_designation}(m) = \mathsf{rm\_raw\_mat\_name}(\psi(m))$ \quad (designation transfer) \\
B6 & $\mathsf{em\_density}(m) = \mathsf{rm\_raw\_mat\_density}(\psi(m))$ \quad (density transfer) \\
B9 & $\mathsf{mi\_make\_or\_buy}(\varphi(p)) = \mathsf{make}$ \quad (all design parts are ``make'' items) \\
\bottomrule
\end{tabular}
}
\end{table}

Axiom B9 deserves special attention: it encodes the assumption that all design parts correspond to manufactured (not purchased) items. This is a \emph{conditional} axiom: the bridge applies only to the ``make'' fragment of the mBOM. Purchased items ($\mathsf{make\_or\_buy} = \mathsf{buy}$) lie outside the scope of the verified correspondence.

\subsubsection{Verification results}

Nine SMT tests (B1, B2, B3, B4a, B4b, B5, B6, B7, B8) evaluate the bridge. Table~\ref{tab:z3-bridge-em} summarizes representative verdicts; timing medians are reported centrally in Section~\ref{subsec:res-equivalence}.

\begin{table}[t]
\centering
\caption{Z3 verification results for bridge $\mathbb{T}_E \leftrightarrow \mathbb{T}_M$.}
\label{tab:z3-bridge-em}
\scriptsize
\begin{tabular}{llP{11cm}}
\toprule
\textbf{Test} & \textbf{Z3} & \textbf{Interpretation} \\
\midrule
B1 & \texttt{sat} & Full $\mathbb{T}_E+\mathbb{T}_M+$ bridge encoding consistent (40 axioms in the SMT instance) \\
B2 & \texttt{unsat} & Bridge forces the material functional dependency across the theory boundary \\
B3 & \texttt{unsat} & Round-trip violation on the bridged attributes is impossible in the encoding \\
B5 & \texttt{unsat} & \textbf{Make/buy obstruction}: a buy item cannot satisfy the bridge conditions \\
B7 & \texttt{unsat} & Material injectivity transfers through $\psi$ on the verified fragment \\
\bottomrule
\end{tabular}
\end{table}

\textbf{Test B5 (make/buy obstruction)} is a key applicability check: when the condition $\mathsf{make\_or\_buy} = \mathsf{make}$ is replaced by $\mathsf{buy}$, the bridge becomes inconsistent. Z3 returns \texttt{unsat}: no model can satisfy both the bridge axioms and the assumption that a bridged item is ``buy.'' This makes explicit that the verified bridge covers only the ``make'' fragment. An ad~hoc mapper would either silently skip the routing data or produce an error without identifying that the failure comes from violating the bridge applicability condition.

\subsection[Bridge T\_M to T\_S: manufacturing to service]{Bridge Verification from mBOM to sBOM}
\label{subsec:bridge-ms}

\subsubsection{Sort correspondences}

Three bridge morphisms connect manufacturing to service:
\begin{align}
\alpha &: \mathsf{ManufItem} \to \mathsf{ServUnit} \label{eq:alpha} \\
\beta &: \mathsf{RawMaterial} \to \mathsf{SpareKit} \label{eq:beta} \\
\gamma &: \mathsf{RoutingStep} \to \mathsf{MaintTask} \quad \text{(Skolem witness)} \label{eq:gamma}
\end{align}

\subsubsection{Bridge axioms and verification}

The bridge comprises 12~axioms (C1--C12) including:
\begin{itemize}
    \item C1: $\mathsf{mi\_item\_id}(mi) = \mathsf{su\_id}(\alpha(mi))$ \quad (identifier preservation)
    \item C5: $\mathsf{su\_is\_repairable}(\alpha(mi)) = \mathsf{true}$ \quad (all manufactured items are repairable)
    \item C8: $\mathsf{rm\_raw\_mat\_name}(rm) = \mathsf{sk\_kit\_name}(\beta(rm))$ \quad (material traceability)
\end{itemize}

Axiom C5 is the analogue of B9: it constrains the bridge to repairable items. Non-repairable service units therefore lie outside the scope of the correspondence.

Seven SMT tests evaluate the bridge encoding. Test C3 (\texttt{unsat}) captures the \textbf{repairable applicability limit}: when $\mathsf{is\_repairable} = \mathsf{false}$, the bridge assumptions become inconsistent. Test C6 (\texttt{unsat}) shows that density coherence propagates through $\beta$: the functional dependency on raw-material name constrains the associated spare-kit names, even though $\mathbb{T}_S$ has no explicit density attribute.

\subsection{Composed Verification for a Digital-Thread Fragment}
\label{subsec:composition}

Pairwise bridges between adjacent lifecycle views are necessary but not sufficient for a Digital Thread: what matters operationally is whether local correspondences can be \emph{composed} without losing track of the conditions that make each link valid. This is where the topos-theoretic framework provides a structural advantage over ad~hoc chaining---the fact that equivalences of toposes compose guarantees that composed bridges are well-founded (Section~\ref{sec:foundations}). Here the composition yields a transitive correspondence $\mathbb{T}_E \leftrightarrow \mathbb{T}_S$: from engineering design to maintenance.

\subsubsection{Composed morphisms}

The composed bridge morphisms are:
\begin{align}
\alpha \circ \varphi &: \mathsf{DesignPart} \to \mathsf{ServUnit} \label{eq:composed-1} \\
\beta \circ \psi &: \mathsf{EngMaterial} \to \mathsf{SpareKit} \label{eq:composed-2} \\
\gamma \circ \sigma &: \mathsf{DesignPart} \to \mathsf{MaintTask} \label{eq:composed-3}
\end{align}

This composition provides a solver-checked description of a \emph{Digital Thread} fragment: a chain of verified bridge specifications connecting the engineering, manufacturing, and service views of a product. In the present paper, the composition is established at the level of the bridge encodings and the associated checks, rather than as a full proof of Morita equivalence for the complete industrial theories.

\subsubsection{Composed obstruction}

The composed correspondence applies only when both bridge conditions hold:
the $\mathbb{T}_E \leftrightarrow \mathbb{T}_M$ link requires
$\mathsf{make\_or\_buy} = \mathsf{make}$, and the
$\mathbb{T}_M \leftrightarrow \mathbb{T}_S$ link requires
$\mathsf{is\_repairable} = \mathsf{true}$.

\subsubsection{Verification results}

Seven SMT tests (D1--D7) verify the composed bridge, with 63~axioms loaded simultaneously (Table~\ref{tab:z3-composition}):

\begin{table}[t]
\centering
\caption{Z3 verification results for the composed bridge $\mathbb{T}_E \leftrightarrow \mathbb{T}_S$.}
\label{tab:z3-composition}
\scriptsize
\begin{tabular}{llP{11cm}}
\toprule
\textbf{Test} & \textbf{Z3} & \textbf{Interpretation} \\
\midrule
D1 & \texttt{sat} & Full composition consistent \\
D2 & \texttt{unsat} & End-to-end round-trip violation on the bridged attributes is impossible \\
D4 & \texttt{unsat} & Material traceability is preserved across the two bridges in the encoding \\
D5 & \texttt{unsat} & Composed obstruction: violating the bridge conditions makes the composition inconsistent \\
D7 & \texttt{sat} & Non-trivial model: make/buy and repairable/non-repairable entities coexist outside the bridge scope \\
\bottomrule
\end{tabular}
\end{table}

\textbf{Test D2 (end-to-end round-trip)} confirms that, on the encoded bridgeable fragment, a design part traversing the chain engineering $\to$ manufacturing $\to$ service and back recovers its original attributes.

\textbf{Test D5 (composed obstruction)} confirms that the composed bridge fails when its applicability conditions are violated. In the current SMT encoding, the demonstrated obstruction is a non-repairable service unit: Z3 returns \texttt{unsat}, showing that no design part can satisfy the composed bridge under that condition. The check localizes the failure to the $\mathbb{T}_M \leftrightarrow \mathbb{T}_S$ link in the composed bridge specification.

\textbf{Test D7 (non-trivial mixed model)} constructs a model where make/buy and repairable/non-repairable items coexist: the bridge applies to the ``make $\wedge$ repairable'' fragment and gracefully excludes the rest, demonstrating partial bridge consistency on an industrial-realistic data mix rather than a proof of equivalence for the full industrial theories.

%==============================================================================
\section{External Bridge-Coverage Validation on NIST Lifecycle Data}
\label{sec:nist}
%==============================================================================

This section evaluates the approach on an open benchmark derived from NIST lifecycle data~\cite{Hedberg2019NISTData} (dataset DOI \texttt{10.18434/T4/1503154}). The purpose is narrower than the solver-backed curated case: rather than theorem-level verification, the benchmark provides externally verifiable evidence that the bridge methodology yields interpretable correspondence and obstruction diagnostics on public lifecycle artifacts not designed for the method.

\subsection{Benchmark Scope and Public Lifecycle Views}
\label{subsec:nist-theories}

We organized the public artifacts into three lifecycle views, each formalized as a finitary geometric theory (starred notation distinguishes them from the curated theories of Section~\ref{sec:case-industrial}): a \emph{design view} $\mathbb{T}_D^*$ derived from CAD/product-definition data (parts, assemblies, identifiers, nominal properties); a \emph{manufacturing view} $\mathbb{T}_M^*$ derived from NC-code and MTConnect traces (produced instances, operations, machine events); and an \emph{inspection view} $\mathbb{T}_Q^*$ derived from QIF reports (inspected instances, measured characteristics, conformance data). These are bridge-oriented abstractions, not complete formalizations of STEP, MTConnect, or QIF. After filtering and deduplication, the package yielded 10~design-side, 86~manufacturing-side, and 59~inspection-side artifacts.

\begin{table}[t]
\centering
\caption{Open NIST digital-thread views, extracted artifacts, and bridge abstractions.}
\label{tab:nist-theories}
\scriptsize
\resizebox{\textwidth}{!}{%
\begin{tabular}{l l c c c c P{3.7cm}}
\toprule
\textbf{Theory} & \textbf{Source artifacts} & \textbf{Extracted artifacts} & \textbf{Sorts} & \textbf{Functions} & \textbf{Axioms} & \textbf{Main lifecycle role} \\
\midrule
$\mathbb{T}_D^*$ & CAD / product definition / STEP-like data & 10 & 4 & 6 & 2 & Design-side product definitions, identifiers, revisions, and assembly membership \\
$\mathbb{T}_M^*$ & NC-code + MTConnect traces & 86 & 4 & 10 & 2 & Part runs, NC programs, machine binding, and operation-sample telemetry \\
$\mathbb{T}_Q^*$ & QIF inspection reports & 59 & 5 & 8 & 2 & Inspected parts, inspection runs, feature definitions, and measured results \\
\bottomrule
\end{tabular}
}
\end{table}

\subsection{Bridge Abstractions and Evaluation Protocol}
\label{subsec:nist-bridges}

We defined two direct bridges and one composed bridge. The bridge $\mathbb{T}_D^* \leftrightarrow \mathbb{T}_M^*$ connects design entities to manufacturing entities through identifier preservation and part-to-produced-instance correspondence. The bridge $\mathbb{T}_M^* \leftrightarrow \mathbb{T}_Q^*$ connects manufactured instances to inspected instances with selected relations to measured characteristics. The composed bridge $\mathbb{T}_D^* \leftrightarrow \mathbb{T}_Q^*$ provides a digital-thread fragment at two levels: exact run-level continuity where manufacturing and inspection share stable sample identifiers, and weaker family-level continuity where only the part type (Box, Cover, Plate) is preserved.
\label{subsec:nist-rq}
\label{subsec:nist-metrics}

For each bridge, the evaluation records candidate correspondences, exactly supported correspondences, run-level unmatched cases, and qualitative structural limitations. The 56/60 (93.3\%) figures are run-level coverage numbers on the manufacturing-to-inspection corridor; broader limitations such as family-level granularity mismatch are reported separately as structural findings.

\begin{table}[t]
\centering
\caption{Bridge coverage on the open NIST benchmark. Coverage is computed on the audited candidate set for each bridge; for the manufacturing-to-inspection and composed corridors, the denominator is the 60 manufacturing runs that admit a candidate inspection-side counterpart search.}
\label{tab:nist-coverage}
\scriptsize
\resizebox{\textwidth}{!}{%
\begin{tabular}{P{2.2cm} r r r r P{3.2cm}}
\toprule
\textbf{Bridge} & \textbf{Candidate correspondences} & \textbf{Exactly supported} & \textbf{Coverage (\%)} & \textbf{Run-level unmatched} & \textbf{Matching granularity} \\
\midrule
$\mathbb{T}_D^* \leftrightarrow \mathbb{T}_M^*$ & 86 & 86 & 100.0 & 0 & Part family with run/program attachment \\
$\mathbb{T}_M^* \leftrightarrow \mathbb{T}_Q^*$ & 60 & 56 & 93.3 & 4 & Exact on part family and sample index \\
$\mathbb{T}_D^* \leftrightarrow \mathbb{T}_Q^*$ & 60 & 56 & 93.3 & 4 & Composed exactness on run index, with family-level fallback \\
\bottomrule
\end{tabular}
}
\end{table}

\begin{table}[t]
\centering
\caption{Public-benchmark obstruction audit. Only the first row enters the 56/60 run-level coverage metric of Table~\ref{tab:nist-coverage}; the remaining rows are structural limitations observed outside that denominator.}
\label{tab:nist-obstructions}
\scriptsize
\resizebox{\textwidth}{!}{%
\begin{tabular}{l r P{4.2cm} P{5.2cm}}
\toprule
\textbf{Audit finding} & \textbf{Count} & \textbf{Example} & \textbf{Interpretation} \\
\midrule
Missing run-level identifier counterpart & 4 & \texttt{Box-01}, \texttt{Box-20}, \texttt{Cover-20}, \texttt{Plate-20} & The public QIF package lacks a run-level counterpart for four manufacturing runs; these are the only unmatched cases counted in the 56/60 metric \\
Family-level granularity gap & 3 & Box / Cover / Plate families & Design definitions and QIF features are richer than machine-event streams, so family-level links are stronger than feature-level links; this is a structural limitation, not an additional run-level miss \\
Absent downstream assembly counterpart & 1 & Top-level CAD assembly structure & The public manufacturing/inspection package exposes part-centric data rather than an explicit assembly counterpart; this lies outside the run-level corridor used for the 56/60 metric \\
Conditional applicability failure & 0 & -- & No additional applicability condition of the make/buy or repairable type was needed in this benchmark \\
Incomplete bridge-relevant field population & 0 & -- & No separate missing-field category remained after normalization and identifier audit \\
\bottomrule
\end{tabular}
}
\end{table}

\begin{table}[t]
\centering
\caption{End-to-end digital-thread fragment on the open NIST benchmark.}
\label{tab:nist-fragment}
\scriptsize
\resizebox{\textwidth}{!}{%
\begin{tabular}{P{2.2cm} P{2.4cm} P{2.9cm} P{2.9cm} P{1.8cm}}
\toprule
\textbf{Entity / class} & \textbf{Design view} & \textbf{Manufacturing view} & \textbf{Inspection view} & \textbf{Status} \\
\midrule
Part family & Box, Cover, and Plate definitions & Box, Cover, and Plate runs plus NC programs & Box, Cover, and Plate inspection packages & End-to-end bridged \\
Run / sample index & Revisioned design families only & 60 manufacturing runs & 56 inspection runs & Partial: 56 exact, 4 missing \\
Design revision & Rev.~A--D CAD definitions & Not preserved explicitly & Not preserved explicitly & Partial \\
Assembly structure & Top-level CAD assembly & No explicit assembly entity & No explicit assembly entity & Unbridged \\
Machine-event telemetry & -- & Spindle, feed, tool, block, and status streams & -- & Mfg. only \\
Inspection result metadata & -- & -- & QIF reports, datums, feature definitions, and serials & Inspection only \\
\bottomrule
\end{tabular}
}
\end{table}

\subsection{Bridge Coverage Results and Obstruction Categories}
\label{subsec:nist-results}

The benchmark yields 10~design-side artifacts (9~part definitions and 1~assembly), 86~manufacturing-side artifacts (60~MTConnect runs and 26~NC programs), and 59~inspection-side artifacts (3~inspected-part packages and 56~inspection runs). Identifier-level correspondences are the most robust; feature-level correspondences are more selective because the three views expose different granularities.
\label{subsec:nist-discussion}

On the manufacturing-to-inspection link, 56 of 60 runs admit exact matches by part family and sample index; the four unmatched runs (\texttt{Box-01}, \texttt{Box-20}, \texttt{Cover-20}, \texttt{Plate-20}) lack a run-level QIF counterpart. Failures arise from lifecycle-representation mismatch rather than isolated logical inconsistency. The composed bridge documents an end-to-end digital-thread fragment for the three part families and an exact run-level fragment for 56~runs. Outside this fragment, the method localizes the obstruction rather than failing silently.

Compared with the curated case, this benchmark offers weaker domain completeness but stronger external validity. It should be read as a lifecycle-interoperability proxy, not a literal substitute for all lifecycle views. Its value is twofold: interpretable results on artifacts not designed for the method, and the same diagnostic pattern---a strong exact fragment surrounded by localized, categorizable obstructions rather than opaque failures.

%==============================================================================
\section{Results and Engineering Discussion}
\label{sec:results}
%==============================================================================

Taken together, the three evaluation layers provide complementary evidence: a full equivalence result on a controlled example, conditional bridge verification on an industrially meaningful fragment, and an externally verifiable bridge-coverage study on a public benchmark. This section consolidates the results against the three research questions of Section~\ref{subsec:research-questions}: formalization, qualification, and diagnosis.

\subsection{Verified Transformation Behavior}
\label{subsec:res-equivalence}

The first result addresses RQ1 and part of RQ2. Once bridge axioms are fixed, they support executable transformation encodings, not only abstract equivalence claims. The pedagogical case realizes full round-trip behavior on the modeled attributes; the industrial case demonstrates executable transformations on the explicitly bridged fragment only.

\begin{figure}
\centering
\begin{tikzpicture}[node distance=1.2cm, >=Stealth, font=\scriptsize]
    \node[draw, rounded corners, fill=blue!8, minimum width=1.6cm, minimum height=0.7cm] (js) {Flat JSON};
    \node[draw, rounded corners, fill=green!8, minimum width=1.6cm, minimum height=0.7cm, right=of js] (jg) {Norm. JSON};
    \node[draw, rounded corners, fill=blue!8, minimum width=1.6cm, minimum height=0.7cm, right=of jg] (jr) {Flat JSON};
    \draw[->, thick] (js) -- node[above] {$G$} (jg);
    \draw[->, thick] (jg) -- node[above] {$F$} (jr);
    \node[below=0.3cm of jg, text=green!50!black, font=\scriptsize\bfseries] {source $=$ return \checkmark};
\end{tikzpicture}
\caption{Round-trip verification on concrete data.}
\label{fig:roundtrip}
\end{figure}
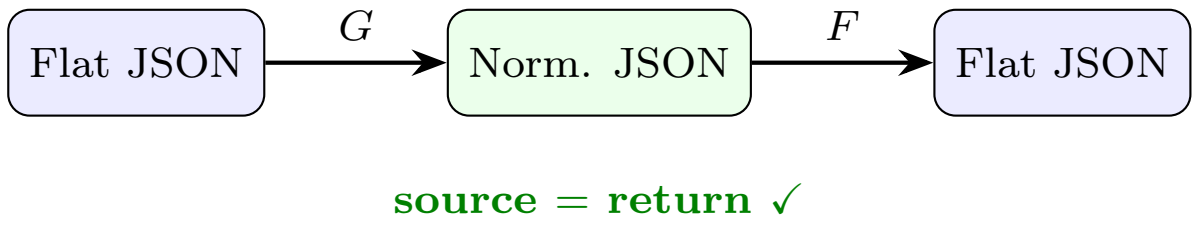

\paragraph{Pedagogical case}
Given a denormalized part instance (e.g., Bearing Housing, AISI~304), Z3 solves the bridge constraints and produces the normalized instance with a constructed Material object, and vice versa. A round-trip $M_A \to M_B \to M_A$ confirms that the original JSON is recovered identically (Figure~\ref{fig:roundtrip}).

\paragraph{Industrial case}

On realistic curated aerospace-style data (Table~\ref{tab:aerospace-parts}: five entities---four make items: HPT~Blade in Inconel~718, Bearing Housing in AISI~304, Wheel Flange and Fan Disk in Ti-6Al-4V, plus one buy item: O-Ring Seal in Viton~FKM), the three-stage transformation demonstrator produces the following results on the explicitly encoded fragment:
\begin{enumerate}
    \item \textbf{eBOM $\to$ mBOM}: each bridgeable \texttt{DesignPart} is mapped to a \texttt{ManufacturedItem}, while routing information is attached through the industrial encoding used in the demonstrator.
    \item \textbf{mBOM $\to$ sBOM}: each bridgeable \texttt{ManufacturedItem} is mapped to a \texttt{ServiceableUnit}, while maintenance-specific data are populated on the encoded service fragment.
    \item \textbf{Round-trip verification on bridged attributes}: eBOM $\to$ mBOM $\to$ eBOM and mBOM $\to$ sBOM $\to$ mBOM recover the explicitly bridged identifiers, names, and material correspondences.
\end{enumerate}
Total solver time for the encoded forward transformations on all 4~make items across both directions is \textbf{0.6\,ms}. Separate solver-backed verification timings are reported in Table~\ref{tab:scalability}. This figure characterizes the demonstrator on the curated scenario; it is not a throughput claim for production integration pipelines.

\subsection{Obstruction Diagnosis and Restricted Interoperability}
\label{subsec:res-obstructions}

The second result addresses RQ3 directly and sharpens RQ2. The framework not only verifies successful bridges; it identifies the precise conditions under which they fail and distinguishes full interoperability from restricted interoperability.

\paragraph{Pedagogical case}
Table~\ref{tab:z3results} consolidates all eight pedagogical verification checks. Tests~1--3 and~5 confirm consistency, structural FD enforcement, round-trip equivalence, and multi-material compatibility. Tests~4a--4b confirm that without the FD axiom, $M_A'$ and $M_B$ are not semantically equivalent. Test~6 shows that a restricted bridge (omitting density) remains consistent without the FD. Test~7 confirms property transfer. Z3 operates in $\mathbf{Set}$; topos-theoretic guarantees are established by Proposition~\ref{prop:equiv}.

\begin{table}[t]
\centering
\caption{All pedagogical Z3 verification results (Tests~1--7).}
\label{tab:z3results}
\scriptsize
\begin{tabular}{lllP{5cm}}
\toprule
\textbf{\#} & \textbf{Z3} & \textbf{Category} & \textbf{Interpretation} \\
\midrule
1 & \texttt{sat} & Consistency & Axiom system is consistent \\
2 & \texttt{unsat} & Equivalence & FD structurally enforced in $M_B$ \\
3 & \texttt{unsat} & Round-trip & Full round-trip equivalence \\
4a & \texttt{sat} & Obstruction & $M_A'$ admits FD-violating states \\
4b & \texttt{unsat} & Obstruction & FD violations cannot be bridged to $M_B$ \\
5 & \texttt{sat} & Consistency & Multiple materials compatible \\
6 & \texttt{sat} & Partial & Restricted bridge consistent without FD \\
7 & \texttt{unsat} & Transfer & FD forces density coherence in $\mathbb{T}_B$ \\
\bottomrule
\end{tabular}
\end{table}

\paragraph{Industrial case}

The industrial case reveals a richer obstruction landscape with three qualitatively distinct failure modes (Table~\ref{tab:obstruction-industrial}):

\begin{table}[t]
\centering
    \caption{Applicability-limit checks on the industrial case.}
\label{tab:obstruction-industrial}
\scriptsize
\begin{tabular}{lllP{6.5cm}}
\toprule
\textbf{Bridge} & \textbf{Condition} & \textbf{Z3} & \textbf{Diagnosis} \\
\midrule
$\mathbb{T}_E \leftrightarrow \mathbb{T}_M$ & $\mathsf{make\_or\_buy} = \mathsf{buy}$ & \texttt{unsat} & Buy items violate bridge applicability axiom B9 \\
$\mathbb{T}_M \leftrightarrow \mathbb{T}_S$ & $\mathsf{is\_repairable} = \mathsf{false}$ & \texttt{unsat} & Non-repairable items violate bridge applicability axiom C5 \\
$\mathbb{T}_E \leftrightarrow \mathbb{T}_S$ & either condition & \texttt{unsat} & Composed bridge requires $\mathsf{make} \wedge \mathsf{repairable}$ \\
\bottomrule
\end{tabular}
\end{table}

The framework identifies which bridge applicability axiom fails in each negative check. On the curated set of 5~aerospace-style parts (4~make + 1~buy), it classifies 4~items as lying within the verified bridgeable fragment and diagnoses the O-Ring Seal ($\mathsf{make\_or\_buy} = \mathsf{buy}$) as out of scope for the bridge, pinpointing axiom B9 as the failing condition.

\paragraph{Restricted rather than failed bridges}
The pedagogical variant $M_A'$ (Test~6 in Table~\ref{tab:z3results}) shows that failure need not be global: a restricted bridge preserves five of six attributes without the FD. This graded reading extends to the industrial case, where only a core fragment satisfies the full eBOM $\leftrightarrow$ mBOM $\leftrightarrow$ sBOM bridge composition (Table~\ref{tab:partial-industrial}).

\begin{table}[t]
\centering
\caption{Partial correspondence analysis on the composed bridge.}
\label{tab:partial-industrial}
\scriptsize
\begin{tabular}{lll}
\toprule
\textbf{Category} & \textbf{Count} & \textbf{Examples} \\
\midrule
End-to-end bridged & 3 & dp\_id $\leftrightarrow$ su\_id, dp\_name $\leftrightarrow$ su\_name, material $\leftrightarrow$ spare kit \\
Conditional & 2 & make\_or\_buy = make; is\_repairable = true \\
Unbridged (eBOM only) & 7 & Assembly, Tolerance, EngChange, revision, yield strength, \ldots \\
Unbridged (mBOM only) & 5 & Supplier, Workstation, lead\_time, \ldots \\
Unbridged (sBOM only) & 5 & mtbf\_hours, task\_type, fm\_occurrence\_rate, \ldots \\
\bottomrule
\end{tabular}
\end{table}

\subsection{Property Transfer Across Lifecycle Views}
\label{subsec:res-transfer}

Equivalence is productive: it transfers constraints across model boundaries. The pedagogical case (Test~7 in Table~\ref{tab:z3results}) confirms that the FD from $\mathbb{T}_A$ forces density coherence in $\mathbb{T}_B$ even without postulating injectivity. In the industrial setting, the functional dependency $\mathsf{em\_designation} \to \mathsf{em\_density}$ in $\mathbb{T}_E$ forces raw-material coherence in $\mathbb{T}_M$, and induces a constraint on spare-kit names in $\mathbb{T}_S$ despite the absence of an explicit density attribute there.

\paragraph{Scalability}
The computational cost remains compatible with design-time verification workflows, but the benchmark should be read as preliminary. All timings were measured on a single machine (Intel Core i7-14700F, 5.4\,GHz boost, 32\,GB RAM, Linux~6.17, Python~3.11, Z3~4.15.5). Unless otherwise stated, the times in Table~\ref{tab:scalability} are medians over five runs from the accompanying benchmark script.

\begin{table}[t]
\centering
\caption{Scalability benchmarks across three scenarios.}
\label{tab:scalability}
\scriptsize
\resizebox{\textwidth}{!}{%
\begin{tabular}{lrrrrr}
\toprule
\textbf{Scenario} & \textbf{Entities} & \textbf{Axioms} & \textbf{Consistency} & \textbf{Round-trip} & \textbf{Obstruction} \\
\midrule
Simple (Part/Material) & 2 & 4 & 1.29\,ms & 1.22\,ms & 0.98\,ms \\
Industrial (eBOM/mBOM/sBOM) & 16 & 63 & 204.9\,ms & 3.3\,ms & 2.8\,ms \\
Synthetic (200 entities) & 200 & 1\,600 & 65.8\,ms & 28.3\,ms & -- \\
\bottomrule
\end{tabular}
}
\end{table}

Across the three scenarios, all reported checks complete in under 1~second. The synthetic benchmark (200~entities, 1\,600~axioms) is structurally simpler than the industrial case and therefore not directly comparable; the industrial consistency check (205\,ms median for 63~axioms involving richer quantifier structure) illustrates that axiom complexity matters more than entity count alone. A broader benchmark campaign would be needed to support asymptotic claims. In practice, the key implication is that industrial schemas can be decomposed into smaller bridge components, checked independently, and then composed---the modular structure of the workflow matters more for scalability than raw solver throughput.

Table~\ref{tab:all-tests} provides a consolidated view of all 31~SMT verification tests across the pedagogical and curated industrial case studies.

\begin{table}[t]
\centering
\caption{All 31~SMT verification tests across both case studies (including 23 industrial tests).}
\label{tab:all-tests}
\scriptsize
\resizebox{\textwidth}{!}{%
\begin{tabular}{llllr}
\toprule
\textbf{Suite} & \textbf{Test} & \textbf{Z3} & \textbf{Checks} & \textbf{Time} \\
\midrule
Pedagogical & 1--3, 4a, 4b, 5--7 (8 tests) & 4~sat, 4~unsat & Consistency, FD, RT, obstruction, partial, transfer & $<$10\,ms \\
\midrule
$\mathbb{T}_E \leftrightarrow \mathbb{T}_M$ & B1--B3, B4a, B4b, B5--B8 (9 tests) & 4~sat, 5~unsat & Consistency, FD transfer, RT, make/buy, injectivity & 81.7\,ms \\
$\mathbb{T}_M \leftrightarrow \mathbb{T}_S$ & C1--C7 & 2~sat, 5~unsat & Consistency, RT, repairable obstruction, density & 34.4\,ms \\
$\mathbb{T}_E \leftrightarrow \mathbb{T}_S$ & D1--D7 & 2~sat, 5~unsat & Composition, E2E RT, traceability, obstruction & 903.9\,ms \\
\bottomrule
\end{tabular}
}
\end{table}

\paragraph{What the method adds}
\label{subsec:results-comparison}
The contribution is not another transformation engine---rule-based mappings, ETL scripts, and platform connectors already provide that. It lies in the \emph{evidence} delivered: whereas schema matching returns ranked candidates and transformation languages execute user-specified rules, this workflow checks interoperability assumptions on a stated fragment and returns either a qualified bridge or a localized obstruction.

\paragraph{Verification scope and non-circularity}
The method is a \emph{verification} tool, not a \emph{discovery} tool: it takes a candidate correspondence as input and determines whether it is semantically valid on a stated fragment, or localizes the failure. The negative tests (e.g., B5/make-buy obstruction) may appear circular, but the inconsistency depends on the interaction of the full axiom set (40~axioms in the E$\leftrightarrow$M encoding); modifying any single bridge axiom changes the derivable obstructions. The engineering value lies in making conditional dependencies explicit and machine-checkable rather than implicit in mapper code. Schema matching and ontology alignment address the upstream question (which correspondences are plausible); this method addresses the downstream question (is a stated correspondence semantically safe, and if not, why).

%==============================================================================
\section{Deployment Path and Practical Implications}
\label{sec:deployment}
%==============================================================================

\subsection{Integration and Expected Benefits}
\label{subsec:deployment-toolchains}

A typical deployment sequence extracts candidate mappings from existing PLM/CAD integration logic, formalizes bridge axioms for high-risk entities, runs SMT checks, and releases only mappings whose semantic assumptions have been validated. Three near-term uses stand out:
\begin{itemize}
    \item \textbf{Earlier identification of unsafe mappings}: incompatible constraints such as the make/buy obstruction can be exposed during design review rather than after exchange failures.
    \item \textbf{More disciplined cross-lifecycle checking}: validated constraints can be reused across lifecycle phases on the explicitly bridged fragment, reducing ad hoc reinterpretation.
    \item \textbf{Traceable mapping decisions}: each decision is linked to a formal axiom and a solver outcome, supporting compliance review and root-cause analysis.
\end{itemize}

\subsection{Pilot Scope and Adoption Requirements}
\label{subsec:deployment-pilot}

The present contribution is a \emph{design-time assurance method for a verified bridgeable fragment}, not a complete formalization of enterprise interoperability. In the aerospace case, that fragment centers on identity, naming, material correspondence, and selected structural relations across engineering, manufacturing, and service BOM views. Many industrially important dimensions remain outside the current bridge: revision and effectivity management, engineering change propagation, configuration and variant rules, supplier substitution, process capability, and the distinction between as-designed, as-built, and as-maintained states. The practical value is therefore precise rather than universal: certify the fragment on which semantic preservation can be justified, and expose the conditions and obstructions outside it.

Extending the approach to real deployment corridors will require richer theories and bridge signatures. Full-process coverage would need temporal and versioned constraints, configuration and variant structures, event- or workflow-level semantics for changes and non-conformities, and explicit treatment of schema drift, local extensions, and partial population of mandatory fields. These are natural next targets for the \emph{Toposes as Bridges} program, but they are not established by the present case study.

An actionable pilot would be the eBOM-to-mBOM corridor for a bounded set of make items (e.g., 50--100 turbine engine parts), with explicit evaluation criteria such as diagnosed make/buy obstructions before deployment and round-trip verification on representative data. The benchmarks reported in Table~\ref{tab:scalability} indicate that solver time at this scale is unlikely to be the primary deployment bottleneck; the larger practical issue is expected to be specification and maintenance effort.

\subsection{Positioning Within the AI Landscape: Symbolic Verification as a Complement to Neural Methods}
\label{subsec:deployment-neurosymbolic}

The workflow presented here is a symbolic AI method: it uses explicit knowledge representation (geometric theories, bridge axioms) and automated reasoning (SMT solving) to produce formal verdicts. This positioning deserves clarification in the context of the broader AI landscape, where neural methods---deep learning, large language models, graph neural networks---dominate many engineering applications.

The key distinction is between \emph{correspondence discovery} and \emph{correspondence verification}. Neural and statistical methods excel at the former: an embedding-based schema matcher can suggest plausible attribute alignments, and a large language model can propose bridge axioms from schema documentation~\cite{Narayan2022,Fernandez2023LLMDisrupt}. However, these methods cannot guarantee that the suggested correspondence preserves semantic properties, cannot compose verified correspondences transitively, and cannot localize the exact axiom responsible for a failure. These are intrinsically symbolic capabilities.

A natural deployment architecture is therefore a \emph{neuro-symbolic pipeline}: (1)~neural methods suggest candidate correspondences from schema structure, documentation, or data distributions; (2)~a domain expert curates and refines the candidates into bridge axiom drafts; (3)~the symbolic workflow presented here verifies, qualifies, or diagnoses the stated correspondence. This pipeline separates the creative step (suggesting correspondences) from the assurance step (proving them safe), assigning each to the AI paradigm best suited for it. Recent work on neuro-symbolic AI~\cite{Garcez2023,Marcus2020} supports precisely this division of labor as a path toward more robust AI systems.

The contribution is therefore not in the SMT engine itself (which is a mature tool), but in the \emph{knowledge-representation and reasoning pipeline} that makes lifecycle interoperability assumptions explicit, machine-checkable, and diagnosable---capabilities that complement neural approaches and that cannot be obtained from statistical methods alone. More broadly, the work demonstrates that Caramello's topos-theoretic framework~\cite{Caramello2010,Caramello2017}, developed within mathematical logic, can be made operational for engineering applications when coupled with appropriate solver-backed tooling.

%==============================================================================
\section{Threats to Validity}
\label{sec:validity}
%==============================================================================

The results should be interpreted in light of the following limitations:
\begin{itemize}
    \item \textbf{Claim strength.} The pedagogical case includes an explicit Morita-equivalence proof; the industrial case relies on bridge encodings and SMT checks on selected fragments, not a full equivalence proof for the complete theories.
    \item \textbf{Fragment scope.} The industrial bridge covers a restricted fragment; revision, effectivity, change workflow, configuration variability, and supplier data remain outside the verified correspondence.
    \item \textbf{Artifact gap.} Demonstrations use curated examples and solver encodings, not production PLM/MES/ERP artifacts; the engineering effort for extraction, normalization, and maintenance in operational environments remains open.
    \item \textbf{Scalability.} The benchmarks are preliminary and should not be read as a general complexity law.
    \item \textbf{NIST snapshot.} The public audit depends on a checked-out snapshot; exact counts may vary if the upstream package changes.
    \item \textbf{Domain assumptions.} The industrial conclusions depend on make-or-buy and repairable conditions; other PLM corridors may require different bridge signatures and validation strategies.
\end{itemize}

%==============================================================================
\section{Conclusion}
\label{sec:conclusion}
%==============================================================================

This paper has presented a symbolic AI workflow for semantic interoperability verification in product lifecycle engineering, combining geometric-theory formalization, bridge morphisms, and SMT solving to verify whether a lifecycle-data fragment preserves meaning or to diagnose the obstruction when it does not.

The evaluation answers the three research questions. For RQ1, semantic correspondences can be formalized as machine-checkable bridge specifications, as the pedagogical Part--Material equivalence proof demonstrates. For RQ2, the curated eBOM/mBOM/sBOM case shows that the formalization supports automated qualification on a bounded industrial fragment, identifying justified correspondences, round-trip attributes, and applicability conditions before deployment. For RQ3, both the curated case and the public NIST benchmark show that the workflow yields engineering-usable diagnosis---localized obstructions, restricted bridgeable fragments, and externally checkable coverage findings---when full interoperability cannot be justified.

The method does not replace operational integration stacks or neural-based correspondence discovery. It provides a design-time semantic-assurance layer---make assumptions explicit, verify the justified fragment, and localize the blocking condition---that complements upstream schema-matching and alignment methods in a neuro-symbolic pipeline.

From a broader perspective, this work provides the first engineering application of Caramello's \emph{Toposes as Bridges} program, which has so far produced results exclusively within mathematical logic and pure mathematics. The present case studies demonstrate that the framework can be made operational for industrial verification, but they only scratch the surface of the available topos-theoretic toolbox. In particular, the subtopos lattice of a classifying topos provides a systematic classification of all possible quotient theories and therefore of all possible partial correspondences between two schemas---a structure that has no counterpart in existing interoperability methods. Sheaf cohomology, sites, and geometric morphism composition offer further instruments for analyzing multi-view consistency, schema evolution, and hierarchical bridge architectures. Exploring this mathematical richness in the engineering context is a promising long-term research direction. Near-term future work should target richer lifecycle constraints, larger version-pinned benchmarks, integration with ML-based correspondence suggestion, tighter links to production integration environments, and measurement of the specification and maintenance effort in practice.

\section*{CRediT Authorship Contribution Statement}
\textbf{Thomas Paviot:} Conceptualization, Methodology, Formal analysis, Software, Validation, Investigation, Writing -- original draft, Writing -- review \& editing, Visualization.\\
\textbf{Virginie Fortineau:} Writing -- review \& editing.\\
\textbf{Samir Lamouri:} Writing -- review \& editing.

\section*{Funding}
This research did not receive any specific grant from funding agencies in the public, commercial, or not-for-profit sectors.

\section*{Data Availability}
The solver-backed results reported in Sections~\ref{sec:case-pedagogical}, \ref{sec:case-industrial}, and \ref{sec:results} were produced by the scripts listed in \ref{app:models}. The external open benchmark used for the public digital-thread validation is the NIST three-component assembly dataset documented in~\cite{Hedberg2019NISTData} and distributed with dataset DOI \texttt{10.18434/T4/1503154}. Because the upstream NIST repository may evolve, the audit should be rerun against a recorded checkout snapshot. No proprietary industrial dataset is used.

\section*{Declaration of Competing Interest}
The authors declare that they have no known competing financial interests or personal relationships that could have appeared to influence the work reported in this paper.

\section*{Declaration of Generative AI and AI-Assisted Technologies in the Writing Process}
During the preparation of this work the authors used Claude (Anthropic) in order to improve the English writing quality and to prepare the manuscript. After using this tool/service, the authors reviewed and edited the content as needed and take full responsibility for the content of the published article.

%==============================================================================
% Bibliography
%==============================================================================
\bibliographystyle{elsarticle-harv}
\bibliography{references}

%==============================================================================
\appendix
%==============================================================================

\section{Proof of Proposition~\ref{prop:equiv}}
\label{app:proof}

We construct the equivalence explicitly in three steps.

\medskip
\noindent\textbf{Step 1: Flattening functor $F$.}
Let $M$ be a model of $\mathbb{T}_B$ in $\mathcal{F}$. We define $F(M)$ as a model of $\mathbb{T}_A$ by:
$\mathsf{Part}^{F(M)} \coloneqq \mathsf{Part}^M$, and for each attribute: $\mathsf{pid}_A^{F(M)} \coloneqq \mathsf{pid}_B^M$, $\mathsf{pname}_A^{F(M)} \coloneqq \mathsf{pname}_B^M$, $\mathsf{mass}_A^{F(M)} \coloneqq \mathsf{mass}_B^M$, $\mathsf{manuf}_A^{F(M)} \coloneqq \mathsf{manuf}_B^M$, and for the material attributes:
\begin{align*}
    \mathsf{mat\_desig}_A^{F(M)} &\coloneqq \mathsf{designation}^M \circ \mathsf{part\_mat}^M \\
    \mathsf{mat\_density}_A^{F(M)} &\coloneqq \mathsf{density}^M \circ \mathsf{part\_mat}^M
\end{align*}

We verify the FD axiom of $\mathbb{T}_A$. If two parts have equal composed designations, injectivity of $\mathsf{designation}^M$ implies they reference the same material, hence have equal densities.

\medskip
\noindent\textbf{Step 2: Granularization functor $G$.}
Let $N$ be a model of $\mathbb{T}_A$ in $\mathcal{F}$. Define $\mathsf{Material}^{G(N)}$ as the image of $\mathsf{mat\_desig}_A^N : \mathsf{Part}^N \to \mathsf{String}^N$. In $\mathbf{Set}$, this is $\{\mathsf{mat\_desig}_A^N(p) \mid p \in \mathsf{Part}^N\}$; in a general topos, it is the image factorization (well-defined because every Grothendieck topos admits epi-mono factorizations~\cite{Johnstone2002}). Then:
\begin{itemize}
    \item $\mathsf{designation}^{G(N)}$ is the inclusion (injective by construction);
    \item $\mathsf{density}^{G(N)}$ maps each $d \in \mathsf{Material}^{G(N)}$ to the density of any part with designation $d$---well-defined \emph{by the FD axiom};
    \item $\mathsf{part\_mat}^{G(N)}(p) \coloneqq \mathsf{mat\_desig}_A^N(p)$;
    \item other attributes are copied directly.
\end{itemize}
Surjectivity holds by construction; injectivity by definition of the image.

\medskip
\noindent\textbf{Step 3: Natural isomorphisms.}
\emph{(a) $F \circ G \cong \mathrm{Id}$.} For a model $N$ of $\mathbb{T}_A$, $F(G(N))$ recovers $N$: $\mathsf{mat\_desig}_A^{F(G(N))} = \mathrm{incl} \circ \mathsf{mat\_desig}_A^N = \mathsf{mat\_desig}_A^N$, and similarly for density.

\emph{(b) $G \circ F \cong \mathrm{Id}$.} For a model $M$ of $\mathbb{T}_B$, $\mathsf{Material}^{G(F(M))}$ is the image of $\mathsf{designation}^M \circ \mathsf{part\_mat}^M$. By surjectivity, this equals $\{\mathsf{designation}^M(m) \mid m \in \mathsf{Material}^M\}$. By injectivity, $\mathsf{designation}^M$ induces a bijection $\mathsf{Material}^M \xrightarrow{\sim} \mathsf{Material}^{G(F(M))}$.

\medskip
\noindent\textbf{Topos-theoretic justification.}
$\mathbb{T}_A$ and $\mathbb{T}_B$ admit a common definitional extension. On the $\mathbb{T}_A$ side, $\mathsf{Material}$ is introduced as the image of $\mathsf{mat\_desig}_A$, with $\mathsf{designation}$ (inclusion), $\mathsf{density}$ (well-defined by the FD), and $\mathsf{part\_mat}$ (corestriction of $\mathsf{mat\_desig}_A$); on the $\mathbb{T}_B$ side, $\mathsf{mat\_desig}_A$ and $\mathsf{mat\_density}_A$ are introduced as the composites of Step~1. Steps~1 and~2 show that each extension satisfies the axioms of the other (the FD on the $\mathbb{T}_B$ side, injectivity and surjectivity on the $\mathbb{T}_A$ side), so the two extensions coincide. Following Caramello~\cite[Chapter~2]{Caramello2017}, definitional extensions preserve classifying toposes; hence $\mathcal{E}_{\mathbb{T}_A} \simeq \mathcal{E}_{\mathbb{T}_B}$. \qed

\section{Implementation Scripts}
\label{app:models}

Table~\ref{tab:scripts} lists the Python scripts and SMT encodings used in this paper and maps each script to the paper section whose results it produces. The only runtime dependency is \texttt{z3-solver} (version~4.15.5.0, installed via \texttt{pip}). For the solver-backed sections, reproducibility means that the scripts regenerate the same satisfiable/unsatisfiable verdicts and timing order of magnitude on the curated artifacts; for the NIST section, reproducibility means that the extraction and correspondence scripts regenerate the reported coverage audit from a pinned public dataset snapshot.

\begin{table}[h!]
\centering
\caption{Implementation scripts and their correspondence to paper sections.}
\label{tab:scripts}
\scriptsize
\resizebox{\textwidth}{!}{%
\begin{tabular}{lll}
\toprule
\textbf{Script} & \textbf{Paper section} & \textbf{What it produces} \\
\midrule
\texttt{simple\_model.py}, \texttt{complex\_model.py} & Sec.~\ref{subsec:twoparts} & Pydantic data models $M_A$ and $M_B$ \\
\texttt{verification\_z3.py} & Sec.~\ref{subsec:instantiation}, Sec.~\ref{subsec:res-obstructions} & Tests 1--7: consistency, FD, round-trip, obstruction, transfer \\
\texttt{transformation\_json\_z3.py} & Sec.~\ref{subsec:res-equivalence} & Bidirectional JSON round-trip $M_A \leftrightarrow M_B$ \\
\texttt{theories\_ebom\_mbom\_sbom.py} & Sec.~\ref{subsec:three-theories} & Theory definitions: 16 sorts, 77 functions, 33 axioms \\
\texttt{bridge\_ebom\_mbom.py} & Sec.~\ref{subsec:bridge-em} & Tests B1--B8: eBOM/mBOM bridge and make/buy obstruction \\
\texttt{bridge\_mbom\_sbom.py} & Sec.~\ref{subsec:bridge-ms} & Tests C1--C7: mBOM/sBOM bridge and repairable obstruction \\
\texttt{composition\_bridge.py} & Sec.~\ref{subsec:composition} & Tests D1--D7: composed bridge and end-to-end round-trip \\
\texttt{transformation\_industrial.py} & Sec.~\ref{subsec:res-equivalence} & Three-stage eBOM$\to$mBOM$\to$sBOM transformation \\
\texttt{benchmark\_scalability.py} & Sec.~\ref{subsec:res-transfer} & Solver timings and synthetic scaling benchmarks \\
\texttt{scripts/extract\_mtc\_entities.py} & Sec.~\ref{sec:nist} & NIST entity extraction from public lifecycle artifacts \\
\texttt{scripts/build\_mtc\_correspondences.py} & Sec.~\ref{sec:nist} & Bridge coverage and correspondence tables \\
\bottomrule
\end{tabular}
}
\end{table}

\end{document}